\documentclass{article} % For LaTeX2e
\usepackage{iclr2027_conference,times}

\usepackage{amsmath,amsfonts,bm}

\def\eqref#1{equation~\ref{#1}}
\def\1{\bm{1}}

\DeclareMathAlphabet{\mathsfit}{\encodingdefault}{\sfdefault}{m}{sl}
\SetMathAlphabet{\mathsfit}{bold}{\encodingdefault}{\sfdefault}{bx}{n}

\usepackage{hyperref}
\usepackage{url}
\usepackage{booktabs}       % professional-quality tables
\usepackage{amsfonts}       % blackboard math symbols
\usepackage{nicefrac}       % compact symbols for 1/2, etc.
\usepackage{microtype}      % microtypography
\usepackage{xcolor}  % colors

\usepackage{amssymb}      % extra math symbols, e.g., \mathbb, \triangleq-related symbols
\usepackage{mathtools}    % extensions/fixes for amsmath
\usepackage{bm}           % bold math symbols, e.g., \bm{v}

\usepackage{algorithm}    % floating algorithm environment
\usepackage{algpseudocode} % algorithmic commands: \State, \For, \If, \Return, etc.

\usepackage{graphicx}     % include figures
\usepackage{caption}      % caption customization
\usepackage{subcaption}   % subfigures, if needed

\usepackage{array}        % better table column control
\usepackage{multirow}     % multirow table cells
\usepackage{enumitem}     % compact and customized lists
\usepackage{wrapfig}

\usepackage{amsmath}

\usepackage[most]{tcolorbox} % 核心宏包，[most] 会加载绝大多数常用库

\usepackage{dsfont}

\usepackage{subcaption}

\usepackage{algpseudocode}

\usepackage{makecell}
\usepackage{listings}
\usepackage[table]{xcolor} 

\usepackage{adjustbox}

\usepackage{colortbl}
\usepackage{tabularx}
\usepackage{siunitx} 
\usepackage{xspace}  
\newcommand{\rebattle}[1]{%
 \begingroup
  \color{black}%
  #1
  \endgroup
}

\title{GEAR: Co-evolving Grounded VLM Agents with Environment-Aligned Rubrics}

\author{%
  \parbox[t]{\dimexpr\textwidth-2\tabcolsep\relax}{%
    \raggedright
    \normalfont
    \textbf{%
  Sikai Bai$^{1,*}$,
  Haoxi Li$^{1,*}$,
  Shuaicheng Li$^{2,\dagger,\ddagger}$,
  Zujie Wen$^{2}$,
  Jie Zhang$^{1,\dagger}$,
  Song Guo$^{1,\dagger}$
}\\[0.6em]
$^{1}$Department of Computer Science and Engineering,
HKUST, Hong Kong, China\\
$^{2}$Ant Group, China\\[0.5em]
$^{*}$Equal contribution\quad
$^{\dagger}$Corresponding authors\quad
$^{\ddagger}$Project leader
  }%
}

\iclrfinalcopy % Uncomment for camera-ready version, but NOT for submission.
\begin{document}

\maketitle
\begin{abstract} \label{01abstract}
Training multi-turn VLM agents from environment feedback remains challenging because outcome rewards indicate whether a trajectory succeeds, but provide limited supervision for why intermediate visual reasoning steps and actions succeed or fail.
Existing dense process rewards are often manually specified or fixed, which makes them difficult to adapt to the evolving trajectory distribution induced by RL.
We propose \textbf{GEAR} (\textbf{G}rounded \textbf{E}nvironment-\textbf{A}ligned \textbf{R}ubrics), a co-evolutionary training framework that jointly optimizes a VLM policy and a rubricator that self-generates grounded rubrics for spatial grounding, action legality, temporal consistency, and transition progress. Each rubric is retained only when its satisfaction is statistically aligned
with grounded environment feedback, and is then evaluated on local visual
transitions to provide turn-level process rewards.
Experiments on multi-turn VLM agent benchmarks show that \textbf{GEAR} improves over SFT and outcome-centric RL baselines, with ablations confirming that environment-aligned rubric evolution is important for stable and interpretable policy improvement.
\end{abstract}
% GEAR first cold-starts rubric following and rubric generation with expert-alignment SFT, and then optimizes the solver and the rubricator through environment-correlated rubric validation during RL.
\section{Introduction} \label{02Introduction}
% paragragh 1
% VLM agent percept,reaon, action in env.--> POMDP, Multi-step interaction, reward sparse --> environment feedback is not enough
% Recent Vision-Language Model (VLM) agents are increasingly expected to solve interactive tasks by perceiving visual states, reasoning over histories, and executing actions in dynamic environments. Unlike static vision-language tasks, agent learning requires decisions under partial observability, where a single observation may reveal only a limited view of the underlying state.
% Therefore, recent work has emphasized the importance of world modeling reasoning for VLM agents, showing that agents must infer current states and predict future transitions in order to act reliably. However, environment rewards usually indicate whether a trajectory succeeds, but provide limited supervision for why intermediate visual reasoning steps and actions succeed or fail. As a result, outcome-centric RL can improve task success while leaving the process that supports grounded decision making underconstrained.
With the rapid advancement of Vision-Language Model (VLM) agents, they are increasingly expected to solve interactive tasks by perceiving visual states, reasoning over histories, and acting within dynamic environments \citep{ma2026vlmsurvey, shinde2025survey}. Unlike static vision-language tasks \citep{liu2025eye, bai2024diprompt}, agent learning requires sequential decisions under partial observability, where each observation provides only a limited view of the underlying state. Consequently, recent research \citep{chen2025vlmwm, zhu2025wmpo} emphasizes world modeling, which infers latent states and predicts transitions, as a key mechanism for reliable performance. However, environmental rewards typically provide sparse supervision focused on trajectory-level success, offering limited guidance for intermediate reasoning steps. Thus, outcome-centric RL may improve task success while leaving the grounded decision-making process underconstrained \citep{wu2025rlvrwm}.

Recent methods address this issue by introducing dense process rewards that supervise intermediate properties \citep{cui2025processrl, ye2025processrl, zhang2025processrl}, such as state estimation 
\citep{chi2025state}, action validity \citep{zhang2026webarbiter}, or transition prediction \citep{wang2025vagen}. These signals can provide more informative guidance than sparse task success, but they are typically manually designed or fixed before RL begins. As a result, predefined criteria can be rigid; as the policy improves and the trajectory distribution shifts, static rewards may saturate or fail to distinguish high-quality reasoning \citep{hubotter2026reinforcement, ye2026policy}. Consequently, multi-turn VLM agents require process supervision that is not only grounded in environment interaction, but also adaptive to the evolving trajectory distribution induced by RL \citep{wang2025vagen}.
Furthermore, while some recent approaches leverage proprietary expert models through APIs to provide expert-level supervision \citep{raghavendra2026agentic}, such supervision incurs prohibitive financial costs and inference latency during the massive exploration required for RL. This limitation highlights the need for a self-sufficient, parameter-efficient paradigm in which a single model can simultaneously act in the environment and adaptively supervise its own learning.

% % introduce rubircs-->current rubrics paradigm not enough
% Rubrics provide a promising interface for such supervision because they express evaluation criteria in an explicit and checkable form \citep{gunjal2025rubrics, pathak2025rubric}. Recent work has shown that rubrics in LLMs can provide structured reward signals beyond binary correctness, and self-evolving rubric methods suggest that models can generate and refine their own supervision criteria for LLM reasoning \citep{shao2025dr, sharma2025researchrubrics, siro2026learning}. However, directly extending these ideas to VLM agents introduces a new grounding problem \citep{chen2025internalizing, chen2026rucl}. \rebattle{Beyond credit assignment shared with text-based agents, VLM rubric evaluation must check visual evidence: plausible reasoning may mislocate objects or overlook obstacles.} In interactive settings, a useful rubric should be more than a textual preference; it should serve as an environment-grounded hypothesis about which process property predicts successful interaction. 
% This motivates our central question: \textbf{\textit{can environment interaction turn self-generated rubrics into adaptive process rewards for VLM agents?}}

% introduce rubircs-->current rubrics paradigm not enough
Rubrics provide a promising interface for such supervision because they express evaluation criteria in an explicit and checkable form \citep{gunjal2025rubrics, pathak2025rubric}. \rebattle{Recent rubric-based methods, including RLCER \citep{sheng2026reinforcing}, generate and adapt evaluation criteria for
complete-response textual reasoning \citep{shao2025dr, siro2026learning}.} However, directly extending \rebattle{response-level text rubrics to multi-turn}VLM agents introduces \rebattle{new grounding and localization challenges}\citep{chen2025internalizing, chen2026rucl}. \rebattle{Beyond credit assignment shared with text-based agents, VLM rubric evaluation must check visual transitions across turns: plausible reasoning may mislocate objects, overlook obstacles, or repeat stale beliefs.}In interactive settings, a useful rubric should be more than a textual preference; it should serve as an environment-grounded hypothesis about which process property predicts successful interaction. This motivates our central question: \textbf{\textit{can environment interaction turn self-generated rubrics into adaptive process rewards for VLM agents?}}

% % method overview: solver rubricator， 4 dimension
% To answer this question, we propose \textbf{GEAR} (\textbf{G}rounded \textbf{E}nvironment-\textbf{A}ligned \textbf{R}ubrics), a co-evolutionary training framework for multi-turn VLM agents. GEAR contains two coupled roles: a solver that generates visual reasoning traces and executable actions, and a rubricator that self-generates grounded rubrics from trajectories and environment feedback. These rubrics describe process-level properties that are central to grounded agent learning, including spatial grounding, action legality, temporal consistency, and transition progress. Unlike static process rewards, self-generated rubrics are not trusted immediately. GEAR validates each rubric by measuring whether rubric satisfaction is statistically aligned with grounded environment feedback, such as task success, return, action legality, or progress toward a goal. Only validated rubrics are used as auxiliary rewards for policy optimization, preventing self-generated supervision from drifting toward textual self-consistency.

% method overview: solver rubricator， 4 dimension

To answer this question, we propose \textbf{GEAR} (\textbf{G}rounded \textbf{E}nvironment-\textbf{A}ligned \textbf{R}ubrics), a co-evolutionary training framework for multi-turn VLM agents. GEAR contains two coupled roles: a solver that generates visual reasoning traces and executable actions, and a rubricator that self-generates grounded rubrics from trajectories and environment feedback. These rubrics describe process-level properties that are central to grounded agent learning, including spatial grounding, action legality, temporal consistency, and transition progress. Unlike static process rewards, self-generated rubrics are not trusted immediately. Rather than scoring complete responses globally, \rebattle{GEAR decouples
trajectory-level validation from turn-level supervision:}  candidate rubrics
are filtered through trajectory-level correlation with environment outcomes,
while a cross-modal verifier evaluates their satisfaction on local visual
transitions to provide turn-level process rewards. This separation reduces
the risk that self-generated supervision drifts toward textual
self-consistency.

% GEAR follows a two-stage training procedure. Expert-alignment SFT first initializes the solver’s ability to learn from rubric-based supervision and the rubricator’s ability to generate grounded criteria. During subsequent RL, the solver learns from environment rewards augmented by validated rubric rewards, while the rubricator adapts its criteria to trajectories generated by the evolving policy. Environment-aligned validation and reward scheduling control the influence of noisy or misaligned rubrics, allowing process supervision to evolve with agent behavior. We evaluate GEAR across multi-turn VLM agent benchmarks against SFT, outcome-centric RL, and proprietary model references. With a 3B backbone, GEAR achieves an overall score of 0.87, outperforming trained baselines using the same backbone and exceeding the evaluated zero-shot proprietary model references. In 3D Navigation, it attains a success rate of 0.87, suggesting benefits for spatial reasoning and \rebattle{multi-turn} decision-making. Ablations support the contributions of rubric validation and evolution, while qualitative analyses show that the evolved rubrics capture failure modes such as invalid actions, stale beliefs, and insufficient transition progress. Together, these results demonstrate the potential of environment-validated, self-generated rubrics as adaptive process supervision for VLM agents.

GEAR follows a two-stage training procedure. Expert-alignment SFT first initializes the solver’s ability to learn from rubric-based supervision and the rubricator’s ability to generate grounded criteria. During subsequent RL, the solver learns from environment rewards augmented by validated rubric rewards, while the rubricator adapts its criteria to trajectories generated by the evolving policy. \rebattle{Historical alignment tracking}and reward scheduling control the influence of noisy or misaligned rubrics, allowing process supervision to evolve with agent behavior. We evaluate GEAR across multi-turn VLM agent benchmarks against SFT, outcome-centric RL, and proprietary model references. With a 3B backbone, GEAR achieves an overall score of 0.87, outperforming trained baselines using the same backbone and exceeding the evaluated zero-shot proprietary model references. In 3D Navigation, it attains a success rate of 0.87, suggesting benefits for spatial reasoning and \rebattle{multi-turn}decision-making. Ablations support the contributions of rubric validation and evolution, while qualitative analyses show that the evolved rubrics capture failure modes such as invalid actions, stale beliefs, and insufficient transition progress. Together, these results demonstrate the potential of environment-validated, self-generated rubrics as adaptive process supervision for VLM agents.

\section{Related Work}\label{03relatedworks}

\textbf{Self-Evolving Agentic Learning} has emerged as a pivotal paradigm for achieving general artificial intelligence by minimizing human intervention through closed-loop optimization \citep{gao2025evosurvey, xiang2026evosurvey}. Early research treated prompts as discrete variables, optimizing them via task-level scoring or iterative instruction proposals based on prior performance. While effective, these methods often overfit to fixed protocols and lack online adaptivity. Recent advancements leverage self-play \citep{lu2025agentevolver, zhang2026memrl, li2026vision, li2026acticl} and self-training \citep{lin2025seagentevolver, bai2026diep, wang2026swe, zhai2025agentevolver}, where a single policy model generates its own training data or provides reward signals during learning. To escape local optima, population-based algorithms employ LLM-based mutations and fitness selection to evolve prompts and agentic workflows \citep{liu2025evocot}. Despite these advances, current methods often suffer from rigidity due to fixed heuristic loops or a heavy reliance on ground-truth signals for failure diagnosis \citep{xu2026alternating}. Unlike previous work that may drift toward textual self-consistency, GEAR \rebattle{anchors self-generated process rubrics to turn-level visual transitions and historically tracked}environment feedback, achieving spatial mastery that surpasses leading proprietary models.

\textbf{Rubric-based Reinforcement Learning.} Structured rubrics have emerged as a pivotal paradigm for providing fine-grained, interpretable reward signals in reinforcement learning \citep{pathak2025rubric, huang2025reinforcement}. Most existing research \citep{li2026deepresearch, li2026rubrichub, raghavendra2026agentic, zhang2026rubricbench} has established the utility of LLM-based judges to decompose high-level objectives into checkable, multi-facet criteria. However, these methods heavily rely on strong proprietary models as graders or expert-tailored data, which introduces prohibitive costs and limits overall scalability \citep{wang2025arise}. \rebattle{Recently, dynamic-rubric methods adapt evaluation criteria to evolving model behavior \citep{xu2026alternating,ye2025self}; notably, RLCER \citep{sheng2026reinforcing} co-evolves a shared policy and rubricator via outcome-correlated selection, yet scores complete responses globally in complete-response textual reasoning \citep{gupta2025understanding}. In contrast, GEAR formulates rubric supervision for multi-turn visual interaction through grounded visual-transition verification, turn-level
reward localization, and historical alignment tracking and gating.}

%By statistically aligning self-proposed rubrics with grounded feedback, it enables high-performance reasoning without proprietary model dependencies.

\section{Preliminaries}
\label{sec:preliminaries}
We first formulate multi-turn VLM agent learning and then clarify why outcome rewards alone provide limited guidance for grounded reasoning. We use these concepts to motivate process-level supervision, which is the basis of our method.

\subsection{Multi-Turn VLM Agent Learning}
\label{sec:prelim_vlm_agents}

We consider interactive vision-language agent tasks in which an agent solves a task through multiple rounds of visual observation, language reasoning, and executable action. Such tasks can be formulated as a POMDP,
\begin{equation}
    \mathcal{M} = (\mathcal{S}, \mathcal{O}, \mathcal{A}, P, \Omega, R, \gamma),
\end{equation}
% where $\mathcal{S}$ is the latent state space, $\mathcal{O}$ is the observation space, $\mathcal{A}$ is the action space, $P$ is the transition function, $\Omega$ is the observation function, $R$ is the environment reward function, and $\gamma \in [0,1]$ is the discount factor.
where $\mathcal{S}, \mathcal{O}, \mathcal{A}$ denote the state, observation, and action spaces, $P,\Omega,R$ denote transition, observation, and reward functions, and $\gamma \in [0,1]$ is the discount factor.

At turn $t$, the agent receives a visual observation $o_t \in \mathcal{O}$, which provides only partial information about the latent state $s_t$. Given a task instruction $x$ and the interaction history
\begin{equation}
    h_t = (x, o_0, a_0, r_0, \ldots, o_{t-1}, a_{t-1}, r_{t-1}, o_t),
\end{equation}
\rebattle{where $r_i$ is the environment reward received after action $a_i$,} a VLM policy $\pi_\theta$ generates a reasoning trace $c_t$ and an executable action $a_t$:
\begin{equation}
    c_t, a_t \sim \pi_\theta(\cdot \mid h_t).
\end{equation}
The action is executed in the environment, which produces a reward $r_t$ and a new observation $o_{t+1}$. Repeating this process for $T$ turns yields a trajectory
\begin{equation}
    \tau = (x, o_0, c_0, a_0, r_0, \ldots, o_{T-1}, c_{T-1}, a_{T-1}, r_{T-1}, o_T).
\end{equation}
The standard RL objective is to optimize the policy to maximize the expected discounted return:
\begin{equation}
    \max_\theta \; \mathbb{E}_{\tau \sim \pi_\theta, P, \Omega}
    \left[
        \sum_{t=0}^{T-1} \gamma^t r_t
    \right].
\end{equation}

Unlike static vision-language question answering, this setting requires the agent to act under partial observability and reason about visual states, action constraints, and future transitions.

\subsection{Outcome Rewards and Process Supervision}
\label{sec:prelim_outcome_process}

A common way to train VLM agents is to optimize environment-derived rewards.
In sparse-reward tasks, the reward may only indicate whether the final
trajectory succeeds:
\begin{equation}
    r^{\mathrm{env}}(\tau) = \mathbb{I}[\tau \text{ succeeds}].
\end{equation}
\rebattle{In this terminal-only case, the same reward can be expressed per turn as
$r_t^{\mathrm{env}}=0$ for $t<T-1$ and
$r_{T-1}^{\mathrm{env}}=r^{\mathrm{env}}(\tau)$.
Thus, a time index does not imply dense feedback.}
Denser environments may additionally provide step-level feedback,
such as action legality, collision penalties, or progress toward a goal:
\begin{equation}
    r_t^{\mathrm{env}} = R(s_t,a_t,s_{t+1}).
\end{equation}
Such rewards are grounded because they are determined by environment dynamics rather than by the language model itself.

However, outcome rewards provide limited guidance on how an agent should interpret visual states, update its reasoning, or choose actions across intermediate steps. This creates a credit-assignment problem in multi-turn VLM agent learning. In this work, we use rubrics as explicit and checkable process criteria, while requiring them to be validated by environment feedback rather than treated as static textual preferences.

\begin{figure}[t]
\vspace{-8pt}
    \centering
    \includegraphics[width=0.95\textwidth]{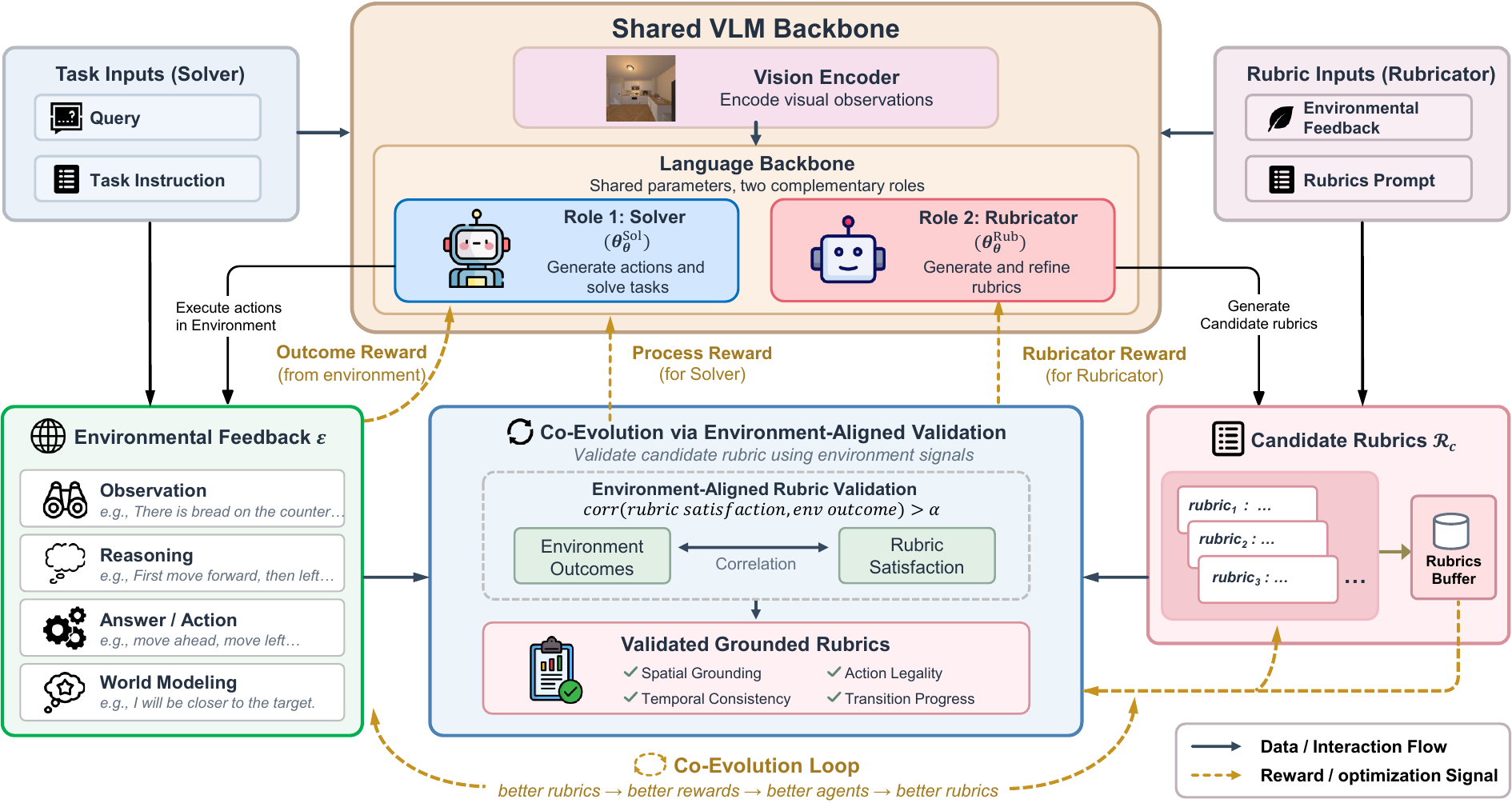}
    \caption{The overview of the \textbf{G}rounded
\textbf{E}nvironment-\textbf{A}ligned \textbf{R}ubrics
(\textbf{GEAR}) framework. A shared VLM backbone instantiates
two roles: a \rebattle{Solver that} generates reasoning traces
and actions, and a Rubricator that proposes candidate criteria.
Through a co-evolution loop, these rubrics are statistically
validated against Environmental Feedback to ensure grounding.
\rebattle{Validated rubrics---addressing spatial, legal, temporal, and
progress dimensions---provide process-level criterion rewards
($r_t^{\mathrm{crit}}$) alongside environment rewards
($r_t^{\mathrm{env}}$) to supervise policy optimization.}}
    \label{fig:main}
\end{figure}

\section{Method}
\label{sec:method}

We introduce \textbf{GEAR} (\textbf{G}rounded \textbf{E}nvironment-\textbf{A}ligned \textbf{R}ubrics), a co-evolutionary framework that converts environment feedback into validated process supervision for multi-turn VLM agents. GEAR uses a shared VLM under two role-specific prompts: a \textit{solver} that generates reasoning traces and executable actions, and a \textit{rubricator} that proposes candidate process rubrics from interaction trajectories and environment feedback.

\subsection{GEAR Overview}
\label{sec:method_overview}

Formally, we instantiate a shared policy $\pi_\theta$ under two roles, denoted by $\pi_\theta^{\mathrm{Sol}}$ and $\pi_\theta^{\mathrm{Rub}}$. Both roles share the same parameter set $\theta$ and are distinguished only by their role-specific prompts.

Given a task instruction $x$ and an interaction history $h_t$, the solver generates a reasoning trace and an executable action:
\begin{equation}
c_t, a_t
\sim
\pi_\theta^{\mathrm{Sol}}(\cdot \mid x, h_t).
\end{equation}
% \begin{equation}
%   (c_t,a_t)\sim\pi^{\mathrm{Sol}}_\theta(\cdot\mid h_t).
% \end{equation}
The action is executed in the environment, producing a new observation $o_{t+1}$ and an environment reward $r_t^{\mathrm{env}}$. After collecting trajectories, the rubricator proposes a set of candidate rubrics:
% \begin{equation}
% \hat{\mathcal{R}}
% \sim
% \pi_\theta^{\mathrm{Rub}}(\cdot \mid x, \tau, z(\tau)),
% \qquad
% \hat{\mathcal{R}} = \{\hat{\rho}_k\}_{k=1}^{K},
% \end{equation}
\begin{equation}
  \widehat{\mathcal R}\sim\pi_\theta^{\mathrm{Rub}}(\cdot\mid x,\tau,z(\tau)),
  \qquad \widehat{\mathcal R}=\{\hat\rho_k\}_{k=1}^{K}.
\end{equation}
\rebattle{Here, $\tau$ is an interaction trajectory. The per-turn environment
reward $r_t^{\mathrm{env}}$ contributes to solver training, while
$z(\tau)=g_{\mathcal E}(\tau)$ summarizes environment feedback,
such as success or return, for rubric generation and validation.
For Sokoban and FrozenLake, where the terminal reward is the
success indicator, $z(\tau)=r_{T-1}^{\mathrm{env}}$. The verifier assesses rubric satisfaction from local observation, reasoning, action, and transition evidence, without receiving
the outcome target.}
%where $\tau$ denotes an interaction trajectory and $z(\tau)$ denotes grounded feedback derived from the environment, such as task success, return, action legality, or progress toward the goal.

% The generated rubrics are treated only as candidates rather than directly used as rewards. GEAR retains a rubric only when its satisfaction is statistically aligned with environment feedback. Validated rubrics provide process rewards to the solver, while their validation outcomes reward the rubricator. As solver updates shift the trajectory distribution, the rubricator continually adapts its criteria to remain informative under the evolving policy, forming a co-evolutionary training loop. Figure~\ref{fig:main} summarizes this process.

The generated rubrics are treated only as candidates rather than directly used as rewards. GEAR retains rubrics \rebattle{through trajectory-level outcome alignment and controls their influence via historical tracking.} Validated rubrics provide \rebattle{turn-level transition}rewards to the solver, while their validation outcomes reward the rubricator. As solver updates shift the trajectory distribution, the rubricator continually adapts its criteria to remain informative under the evolving policy, forming a co-evolutionary training loop. Figure~\ref{fig:main} summarizes this process.

\subsection{Grounded Rubric Generation and Cold Start}
\label{sec:grounded_rubrics}

We parameterize each candidate rubric as
\begin{equation}
\rho_k = (d_k, q_k, w_k),
\end{equation}
where $d_k$ denotes the rubric dimension, $q_k$ is a natural-language or structured criterion, and $w_k \in \mathbb{R}$ is its associated weight.

We consider four dimensions of grounded interaction: \texttt{SpatialGrounding}, \texttt{ActionLegality}, \texttt{TemporalConsistency}, and \texttt{TransitionProgress}. \texttt{SpatialGrounding} evaluates whether the reasoning correctly reflects the visual layout, object relations, and obstacle positions. \texttt{ActionLegality} evaluates whether the executable action obeys environment constraints and avoids invalid transitions, such as collisions or falling into traps. \texttt{TemporalConsistency} evaluates whether the reasoning is updated according to the interaction history rather than repeating stale beliefs. \texttt{TransitionProgress} evaluates whether the action is expected to move the agent toward a more favorable future state, such as reducing the distance to the goal or increasing task progress. Together, these dimensions constrain rubric generation toward grounded interaction properties rather than generic textual qualities.

Before co-evolutionary RL, we initialize both roles with expert-alignment SFT. Details of the cold-start procedure are provided in Appendix~\ref{appendix_SFT}.

\subsection{Environment-Aligned Rubric Validation}
\label{sec:rubric_validation}

Self-generated rubrics may be vague, saturated, or disconnected from actual environment outcomes. GEAR therefore validates each candidate rubric by testing whether its satisfaction is statistically aligned with grounded environment feedback.

Given a trajectory $\tau_i$ and a rubric $\rho_k$, a verifier $\mathcal{V}_\phi$ evaluates whether the trajectory satisfies the rubric:
\begin{equation}
v_{i,k}
=
\mathcal{V}_\phi(\rho_k, \tau_i)
\in {0,1}.
\end{equation}
We use a frozen, offline-distilled verifier throughout RL, which does not receive the environment outcome target $z$ during online verification; see Appendix~\ref{verifier} for distillation and evaluation details.

When step-level evaluation is available, rubric satisfaction can also be evaluated on a local transition:
\begin{equation}
v_{t,k}
=
\mathcal{V}_\phi(\rho_k, h_t, c_t, a_t, o_{t+1}).
\end{equation}
Here, $v_{i,k}$ is used to validate rubrics across trajectories, whereas $v_{t,k}$ is used to construct the turn-level criterion reward below; trajectory-level satisfaction is not directly broadcast as per-step reward. See Appendix~\ref{app:method} for implementation details.

Let $z_i = g_{\mathcal{E}}(\tau_i)$ denote an environment-derived target for trajectory $\tau_i$, such as final success, return, legality, or progress. For each rubric $\rho_k$, we define its satisfaction vector and the corresponding feedback vector as
\begin{equation}
\mathbf{v}_k = [v_{1,k}, \ldots, v_{N,k}],
\qquad
\mathbf{z} = [z_1, \ldots, z_N].
\end{equation}

The same criterion $\rho_k$ is held fixed across the $N$ trajectories used to compute its correlation. For each rollout comparison group, a rubric is retained if it is both environment-aligned and non-degenerate:
% \begin{equation}
% \rho_k \in \mathcal{R}_{\mathrm{valid}}
% \Longleftrightarrow
% \mathrm{corr}(\mathbf{v}_k, \mathbf{z}) > \alpha
% \quad \land \quad
% \mathrm{std}(\mathbf{v}_k) > 0,
% \end{equation}
\begin{equation}
  \rho_k\in\mathcal R^{\mathrm{valid}}
  \Longleftrightarrow
  \operatorname{corr}(\mathbf v_k,\mathbf z)>\alpha
  \;\wedge\;\operatorname{std}(\mathbf v_k)>0
  \;\wedge\;\operatorname{std}(\mathbf z)>0,
\end{equation}
where $\mathrm{corr}(\cdot,\cdot)$ denotes the Pearson correlation coefficient
and $\alpha$ is the correlation threshold.  The first condition selects rubrics whose satisfaction is positively associated with environment outcomes, while the remaining conditions exclude constant rubric satisfaction scores and environment outcomes.

Estimating correlation from a single batch can be unstable when outcome variance is low. GEAR separately maintains a lightweight correlation tracker for each rubric dimension. For dimension $d$, the tracker stores recent satisfaction-feedback pairs:
\begin{equation}
\mathcal{B}_d
\leftarrow
\mathcal{B}_d
\cup
{(v_{i,k}, z_i) : d_k=d},
\end{equation}
and computes a smoothed alignment estimate:
\begin{equation}
\bar{c}_d
\leftarrow
\mathrm{EMA}
\big(
\mathrm{corr}(\mathcal{B}_d)
\big).
\end{equation}

Rubric validity is determined at the individual-rubric level, while the dimension-level EMA is used only for monitoring and reward scheduling; historical rule-level fallback for degenerate rollout groups is detailed in Appendix~\ref{app:method}.

\subsection{Co-Evolutionary Rewards and Optimization}
\label{sec:coevolution_optimization}

GEAR assigns role-specific rewards to the solver and the rubricator. The solver is optimized with environment rewards augmented by validated process supervision, whereas the rubricator is rewarded for generating rubrics that pass environment-aligned validation. This separates rewards for acting in the environment from rewards for generating supervision.

For the solver, validated rubrics are aggregated into a criterion reward at each interaction turn:
\begin{equation}
\label{eq17}
r_t^{\mathrm{crit}}
=
\mathrm{norm}
\left(
\sum_{\rho_k \in \mathcal{R}_{\mathrm{valid}}}
w_k \cdot
\mathcal{V}_\phi(\rho_k, h_t, c_t, a_t, o_{t+1})
\right).
\end{equation}
The total solver reward at training update $u$ is
\begin{equation}
\label{eq18}
r_t^{\mathrm{sol}}
=
r_t^{\mathrm{env}}
+
\lambda^{(u)} r_t^{\mathrm{crit}},
\end{equation}
where $\lambda^{(u)}$ controls the strength of rubric-based process supervision. The criterion reward does not replace environment feedback; rather, it densifies sparse outcome supervision with validated signals indicating which reasoning and action properties are associated with successful interaction.

To prevent noisy rubrics from destabilizing early policy learning, GEAR gradually introduces criterion supervision during warmup using
\begin{equation}
\lambda^{(u)}
=
\min
\left(
1,
\frac{u}{U_{\mathrm{warm}}}
\right)
\lambda_{\max},
\end{equation}
where $u$ denotes the training update and $U_{\mathrm{warm}}$ is the warmup duration.

After warmup, GEAR applies correlation gating using the smoothed environment-alignment estimates. If the moving correlation estimate remains below the threshold for several updates, the criterion reward weight is decayed:
\begin{equation}
\lambda^{(u)}
\leftarrow
\kappa \lambda^{(u)},
\qquad
0 < \kappa < 1,
\end{equation}
where $\kappa$ denotes the decay factor. When the correlation remains persistently low, we set $\lambda^{(u)}=0$ and fall back to pure environment reward. This safeguard reduces the risk that the solver and rubricator reinforce internally consistent but environmentally ungrounded behaviors.

For the rubricator, the alignment reward is defined by the fraction of generated rubrics that pass environment-aligned validation:
\begin{equation}
r_{\mathrm{align}}^{\mathrm{rub}}
=
\frac{K_{\mathrm{valid}}}{K},
\end{equation}
where $K$ is the number of rubric slots specified by the task schema, one for each core dimension, and $K_{\mathrm{valid}}$ counts slots containing a valid rubric. Missing or malformed entries receive zero alignment credit. Task-specific rubric schemas are provided in Appendix~\ref{appendix_prompt}. To ensure stable parsing, we additionally assign a format reward:
\begin{equation}
r_{\mathrm{format}}^{\mathrm{rub}}
=
\mathbb{I}[\mathrm{parse}(\hat{\mathcal{R}})].
\end{equation}
The total rubricator reward is
\begin{equation}
r^{\mathrm{rub}}
=
r_{\mathrm{align}}^{\mathrm{rub}}
+
\eta_{\mathrm{format}}
r_{\mathrm{format}}^{\mathrm{rub}},
\end{equation}
where $\eta_{\mathrm{format}}$ controls the weight of format correctness.

We optimize both roles with standard PPO. Solver advantages are computed from $r_t^{\mathrm{sol}}$, while rubricator advantages are computed from $r^{\mathrm{rub}}$. Because the solver and rubricator share the same parameter set $\theta$, gradients from both role-specific objectives are jointly accumulated to update the shared VLM policy:
\begin{equation}
\mathcal{J}(\theta)
=
\mathcal{J}_{\mathrm{sol}}(\theta)
+
\omega
\mathcal{J}_{\mathrm{rub}}(\theta),
\end{equation}
% where $\mathcal{J}_{\mathrm{sol}}(\theta)$ and $\mathcal{J}_{\mathrm{rub}}(\theta)$ denote the standard PPO objectives for the solver and rubricator roles, respectively, and $\omega$ controls the relative strength of rubricator optimization. More methodology details are provided in Appendix \ref{app:method}.
where $\mathcal{J}_{\mathrm{sol}}(\theta)$ and $\mathcal{J}_{\mathrm{rub}}(\theta)$ denote the standard PPO objectives for the solver and rubricator roles, respectively, and $\omega$ controls the relative contribution of rubricator updates. We do not assume the two objectives are gradient-aligned; Appendix~\ref{app:gear-cost} compares shared and separate optimization as an efficiency--performance trade-off.
\section{Experiments} \label{expeiment}

\begin{table}[!t] 
    \centering
    \caption{Performance comparison across diverse agentic benchmarks. We report the average Success Rate for cognitive puzzles (Sokoban, FrozenLake) and embodied control tasks (Navigation, PrimitiveSkill), alongside perceptual similarity (mean of DINO and DreamSim scores) for the SVG reconstruction task. All trained models utilize Qwen2.5-VL-3B as the common backbone. \textbf{Bold} denotes the optimal performance among trained models. \textbf{Overall} averages the five task-level scores.} 
    \begin{adjustbox}{width=\linewidth}
    \setlength\tabcolsep{1pt}
    \setlength\extrarowheight{3pt}
    \arrayrulecolor[gray]{0.7} 
    \begin{tabular}{l|c|c|cc|c|cccc|c|cc|c|c}
        \toprule
        \multirow{2}{*}{\textbf{Model/Method}} & \multirow{2}{*}{\textbf{Sokoban}} & \multirow{2}{*}{\textbf{FrozenLake}} & \multicolumn{3}{c|}{\textbf{Navigation}} & \multicolumn{5}{c|}{\textbf{PrimitiveSkill}} & \multicolumn{3}{c|}{\textbf{SVG}} & \multirow{2}{*}{\textbf{Overall}} \\ 
        \cmidrule(lr){4-14}
        &  &  & Base & Common & \textbf{Average} & Place & Stack & Drawer & Align & \textbf{Average} & Dino & DreamSim & \textbf{Average} &  \\ 
        \hline
        \multicolumn{15}{c}{\color{gray}Open-Source Models} \\
        \hline
        \color{gray}Qwen2.5-VL-72B \citep{Qwen-VL} & \color{gray}0.18 & \color{gray}0.44 & \color{gray}0.72 & \color{gray}0.75 & \color{gray}0.73 & \color{gray}\textbf{1.00} & \color{gray}0.50 & \color{gray}0.00 & \color{gray}\textbf{1.00} & \color{gray}0.44 & \color{gray}0.89 & \color{gray}0.62 & \color{gray}0.76 & \color{gray}0.51 \\ 
        \color{gray}Qwen2.5-VL-7B \citep{Qwen-VL} & \color{gray}0.13 & \color{gray}0.14 & \color{gray}0.28 & \color{gray}0.39 & \color{gray}0.34 & \color{gray}0.00 & \color{gray}0.00 & \color{gray}0.00 & \color{gray}0.75 & \color{gray}0.19 & \color{gray}0.83 & \color{gray}0.28 & \color{gray}0.55 & \color{gray}0.27 \\
        \color{gray}Qwen2.5-VL-3B \citep{Qwen-VL} &\color{gray} 0.14 &\color{gray} 0.14 &\color{gray} 0.22 &\color{gray} 0.27 &\color{gray} 0.24 &\color{gray} 0.00 &\color{gray} 0.00 &\color{gray} 0.00 &\color{gray} 0.00 &\color{gray} 0.00 &\color{gray} 0.80 &\color{gray} 0.27 &\color{gray} 0.54 &\color{gray} 0.21 \\
        \color{gray}VLM-R1-3B \citep{shen2025vlm} &\color{gray} 0.13 &\color{gray} 0.13 &\color{gray} 0.31 &\color{gray} 0.34 &\color{gray} 0.33 &\color{gray} 0.00 &\color{gray} 0.00 &\color{gray} 0.00 &\color{gray} 0.00 &\color{gray} 0.00 &\color{gray} 0.81 &\color{gray} 0.28 &\color{gray} 0.55 &\color{gray} 0.23 \\
        \hline
        \multicolumn{15}{c}{\color{gray}Proprietary Models} \\
        \hline
        \color{gray}Gemini 2.5 Pro\citep{google2025gemini} & \color{gray}0.58 & \color{gray}0.78 & \color{gray}0.63 & \color{gray}0.63 & \color{gray}0.63 & \color{gray}0.63 & \color{gray}0.63 & \color{gray}0.00 & \color{gray}0.75 & \color{gray}0.50 & \color{gray}0.93 & \color{gray}0.78 & \color{gray}0.86 & \color{gray}0.67 \\
        \color{gray}Claude 4.5 Sonnet \citep{Anthropic_claude_sonnet_4.5} & \color{gray}0.31 & \color{gray}0.80 & \color{gray}0.67 & \color{gray}0.67 & \color{gray}0.67 & \color{gray}0.63 & \color{gray}0.50 & \color{gray}0.00 & \color{gray}\textbf{1.00} & \color{gray}0.53 & \color{gray}\textbf{0.95} & \color{gray}\textbf{0.81} & \color{gray}\textbf{0.88} & \color{gray}0.64 \\
        \color{gray}GPT-5 \citep{singh2025openai}& \color{gray}\textbf{0.70} & \color{gray}0.77 & \color{gray}0.75 & \color{gray}0.81 & \color{gray}0.78 & \color{gray}\textbf{1.00} & \color{gray}0.63 & \color{gray}0.00 & \color{gray}\textbf{1.00} & \color{gray}0.66 & \color{gray}\textbf{0.95} & \color{gray}0.75 & \color{gray}0.85 & \color{gray}0.75 \\
        \hline
        %\rowcolor{gray!25}
        \multicolumn{15}{c}{\color{gray}RL \& World Modeling Baselines (Backbone: Qwen2.5-VL-3B)} \\  \hline
       \color{gray} Vanilla-PPO \citep{wang2025vagen} & \color{gray}0.18 & \color{gray}0.21 & \color{gray}0.32 & \color{gray}0.25 & \color{gray}0.29 &\color{gray} 0.00 & \color{gray}0.00 & \color{gray}0.00 & \color{gray}0.00 & \color{gray}0.00 & \color{gray}0.83 & \color{gray}0.44 & \color{gray}0.64 & \color{gray}0.26 \\     
        \color{gray}VAGEN-Full \citep{wang2025vagen} & \color{gray}0.79 & \color{gray}0.74 & \color{gray}0.80 & \color{gray}0.81 & \color{gray}0.81 & \color{gray}\textbf{1.00} & \color{gray}\textbf{0.88} & \color{gray}\textbf{1.00} & \color{gray}\textbf{1.00} & \color{gray}0.97 & \color{gray}0.91 & \color{gray}0.67 & \color{gray}0.79 & \color{gray}0.82 \\
        \hline
        \rowcolor{gray!25}
        \multicolumn{15}{c}{\rebattle{Rubric-based Variants (Backbone: Qwen2.5-VL-3B)}} \\ 
         \rowcolor{gray!10}\color{gray}SFT & \color{gray}0.30 & \color{gray}0.21 & \color{gray}0.43 & \color{gray}0.39 & \color{gray}0.41 & \color{gray}0.00 & \color{gray}0.00 & \color{gray}0.00 & \color{gray}0.50 & \color{gray}0.13 & \color{gray}0.85 & \color{gray}0.48 & \color{gray}0.67 & \color{gray}0.35 \\
         \rowcolor{gray!10}\color{gray}Training-Free \footnotemark & \color{gray}0.42 & \color{gray}0.26 & \color{gray}0.45 & \color{gray}0.42 & \color{gray}0.44 & \color{gray}0.00 & \color{gray}0.00 & \color{gray}0.00 & \color{gray}0.13 & \color{gray}0.04 & \color{gray}0.86 & \color{gray}0.54 & \color{gray}0.70 & \color{gray}0.37 \\
         
          \rowcolor{gray!10}GEAR (Ours) & \textbf{0.86} & \textbf{0.82} & \textbf{0.85} & \textbf{0.88} & \textbf{0.87} & \textbf{1.00} & \textbf{0.88} & \textbf{1.00} & \textbf{1.00} & \textbf{0.97} & 0.93 & 0.72 & 0.83 & \textbf{0.87} \\

        \bottomrule
    \end{tabular}
    \end{adjustbox}
    \label{tab:comparison}
     \vspace{-10pt}
\end{table}

\footnotetext{In the training-free paradigm, we utilize Gemini 2.5 Pro as a rubricator, where the backbone model explores eight candidate trajectory directions per iteration. The optimal trajectory is subsequently selected based on the highest score yielded by the generated rubrics.}

\subsection{Experimental Setup}
\textbf{Environments.} 
We evaluate GEAR across a diverse suite of five distinct tasks, \rebattle{spanning 2D cognitive grid puzzles (Sokoban \citep{sokoban} and FrozenLake \citep{towers2024frozenlake}), embodied 3D control (Navigation \citep{kolve2017frozenlake, yang2025frozenlake} and PrimitiveSkill \citep{nasiriany2022maniskill, tao2024maniskill3}), and SVG reconstruction \citep{rodriguez2025starvector}.} These environments assess the agent's ability to perform multi-step planning, spatial grounding, and cross-modal alignment.  Detailed task descriptions and environment settings are provided in Appendix \ref{appendix_enviroment}.

\textbf{Metrics.}
We assess agent performance in puzzles and manipulation via Success Rate (SR), using a sparse reward structure triggered solely by goal achievement. For SVG generation, we calculate a multi-faceted similarity score by combining DINO \citep{caron2021dino} and DreamSim \citep{fu2023dreamsim} to evaluate visual fidelity. Refer to Appendix \ref{appendix_metics} for the detailed metric configuration.
%The performance of GEAR is quantified using evaluation metrics tailored to the functional requirements of each task domain. For \textit{\textbf{success-based tasks}} (Sokoban, FrozenLake, Navigation, and PrimitiveSkill), we report the Success Rate (SR), defined as $\mathbb{E}_{\tau \sim \mathcal{D}}[f(\tau)]$ where $f(\tau) \in \{0, 1\}$. These tasks utilize sparse binary rewards ($R \in \{0, 10\}$) triggered only upon goal completion.  For \textit{\textbf{generative tasks}} (SVG Reconstruction), we measure performance via a composite similarity metric aggregating DreamSim $\mathbb{E}_{\tau \sim \mathcal{D}}[g(\tau)]$ and DINO $\mathbb{E}_{\tau \sim \mathcal{D}}[h(\tau)]$ scores of the final output. Unlike other domains, SVG reconstruction employs dense rewards computed from the visual similarity between generated and target images. See Appendix A.1 for formal definitions.

\textbf{Baseline.} To comprehensively evaluate GEAR, we compare it against three categories of baselines. First, we benchmark against foundation models, including open-source Qwen2.5-VL (3B, 7B, 72B) \citep{Qwen-VL}. We also include zero-shot evaluations of proprietary models as reference results like GPT-5 \citep{singh2025openai} and Gemini 2.5 Pro \citep{google2025gemini}. Second, we include RL and world-modeling frameworks, specifically Vanilla-PPO and VAGEN-Full \citep{wang2025vagen}. Finally, we evaluate process-level variants, including SFT and a Training-Free version using static rubrics. 
 To ensure a fair comparison, all RL-based methods and variants utilize the Qwen2.5-VL-3B backbone.

\textbf{Implementation Details.}
We train GEAR using decoupled learning rates to optimize different architectural components: $1 \times 10^{-6}$ for the prediction loss and RL actor, while the critic uses a higher rate of $1 \times 10^{-5}$. All experiments are conducted with a global batch size of $128$. \rebattle{Following Eq.~(\ref{eq17}), we normalize the weighted satisfaction score of the environment-validated rubrics to $[0,1]$ using its attainable minimum and maximum, as detailed in Appendix~\ref{app:gear-scheduling}. The resulting rubric-based criterion reward $r_t^{\mathrm{crit}}$ is combined with the environment reward according to Eq.~(\ref{eq18}).} \rebattle{We set the maximum rubric-reward weight to $\lambda_{\max}=0.2$, the rubricator optimization factor to $\omega=0.01$, and the correlation threshold to $\alpha=0.1$.} During rollouts and inference, we employ a VLM generation temperature of $0.7$ to balance diversity and precision. For the verifier, we distill Qwen2.5-VL-3B based on the verification responses from Gemini 2.5 Pro. Verifier training and evaluation are provided in Appendix \ref{appendix_SFT}. For additional hyperparameter configurations, please refer to Appendices \ref{appendix_enviroment} and \ref{appendix_prompt}.
%We conduct the training of GEAR using decoupled learning rates to optimize different components of the architecture. Specifically, a learning rate of $1 \times 10^{-6}$ is applied to both the prediction loss optimization and the RL actor, while the critic is optimized with a higher rate of $1 \times 10^{-5}$. All experiments utilize a global training batch size of $128$. To address the non-stationarity and high variance inherent in the training process, we implement a reward normalization scheme consistent with prior literature. This involves dividing intrinsic rewards by the running standard deviation of their corresponding returns. The correlation threshold $\alpha$ is maintained at $0.1$. To balance exploration and exploitation, we set the relative strength factor for rubricator optimization to $\omega = 0.01$, and the rubric-based process supervision parameter is fixed at $\lambda_t = 0.1$ for all evaluation environments. During the inference and rollout phases, the VLM generation temperature is set to $0.7$ to ensure an optimal balance between output diversity and precision. For a comprehensive list of hyper-parameter settings, please refer to Appendix B.7.

\subsection{Main Results}
As shown in Table~\ref{tab:comparison}, GEAR achieves the highest overall score of 0.87 on the evaluated benchmarks with a compact 3B backbone, surpassing the zero-shot results of GPT-5 (0.75) and Claude Sonnet 4.5 (0.64). This breakthrough is driven by a co-evolutionary paradigm that internalizes environment-aligned rubrics as dense process-level supervision, effectively resolving the multi-turn credit-assignment problem. 
Specifically, GEAR demonstrates remarkable versatility across diverse agentic tasks. \textit{\textbf{Cognitive Logic Mastery:}} GEAR attains a 0.86 success rate in Sokoban and 0.82 in FrozenLake, outmaneuvering massive proprietary models in intricate planning. These results substantiate that parameter-efficient agents can overcome complex reasoning bottlenecks when intermediate trajectories are guided by grounded, self-generated rubrics.
\textit{\textbf{Physical \& Spatial Grounding:}} With a dominant 0.97 success rate in PrimitiveSkill and 0.87 in Navigation, \rebattle{these results suggest that anchoring reasoning in physical constraints allows compact models to master complex manipulation and spatial reasoning across interaction turns more effectively than frontier generalized engines on the evaluated benchmarks.}
\textit{\textbf{Cross-Modal Precision:}} In SVG reconstruction, GEAR achieves a 0.83 similarity score, showcasing high-precision alignment between abstract code and visual targets. This demonstrates that our process-level supervision effectively bridges the gap between high-level reasoning and generative execution.
Overall, GEAR's core contribution is a grounded temporal credit-assignment mechanism
that combines trajectory-level outcome alignment with local visual-transition
verification and turn-level reward localization. \rebattle{This innovation allows a 3B-parameter model to achieve strong performance on the evaluated multi-turn tasks.} By bridging the gap between reasoning and execution, GEAR provides an effective framework for training multimodal agents with grounded, adaptive
process supervision. Moreover, three-seed results for the main trained baselines and GEAR are provided in Appendix \ref{app:gear-seeds}.
\subsection{Ablation Studies}

\begin{table}[!t] 
    \centering
    \caption{Performance comparison of different components in GEAR.}
    \begin{adjustbox}{width=0.85\linewidth}
    \setlength\tabcolsep{1pt}
    \setlength\extrarowheight{3pt}
    \arrayrulecolor[gray]{0.7} 
    \begin{tabular}{l|c|c|cc|c|cc|c}
        \toprule
        \multirow{2}{*}{\textbf{Model/Method}} & \multirow{2}{*}{\textbf{Sokoban}} & \multirow{2}{*}{\textbf{FrozenLake}} & \multicolumn{3}{c|}{\textbf{Navigation}}  & \multicolumn{3}{c}{\textbf{SVG}}  \\ 
        \cmidrule(lr){4-9}
        &  &  & Base & Common &\textbf{Average} & Dino & DreamSim & \textbf{Average}  \\ 
        
        \hline
        \color{gray}Baseline & \color{gray}0.18 & \color{gray}0.21 & \color{gray}0.32 & \color{gray}0.25 & \color{gray}0.29 & \color{gray}0.83 & \color{gray}0.44 & \color{gray}0.64  \\ 
        \hline
        \color{gray} w/o SFT Cold-Start & \color{gray}0.62 & \color{gray}0.66 & \color{gray}0.68 & \color{gray}0.64 & \color{gray}0.66   & \color{gray}0.80 & \color{gray}0.46 & \color{gray}0.63  \\
        \color{gray} w/o Rubric Validation & \color{gray}0.79 & \color{gray}0.76 & \color{gray}0.76 & \color{gray}0.80 & \color{gray}0.78   & \color{gray}0.90 & \color{gray}0.68 & \color{gray}0.79  \\
        \color{gray} w/o Rubric Evolution& \color{gray}0.78 & \color{gray}0.78 & \color{gray}0.75 & \color{gray}0.77 & \color{gray}0.76   & \color{gray}0.92 & \color{gray}0.69 & \color{gray}0.81  \\
        \color{gray} w/o Rubric Scheduling & \color{gray}0.82 & \color{gray}0.80 & \color{gray}0.82 & \color{gray}0.84 & \color{gray}0.84   & \color{gray}0.93 & \color{gray}0.71 & \color{gray}0.82  \\

        \hline
        \rowcolor{gray!25}
          \rowcolor{gray!10}GEAR (Ours) & \textbf{0.86} & \textbf{0.82} & \textbf{0.85} & \textbf{0.88} & \textbf{0.87}   & \textbf{0.93} & \textbf{0.72} & \textbf{0.83}  \\
        \rowcolor{gray!25}
        
        \bottomrule
    \end{tabular}
    \end{adjustbox}
    \label{tab:components}
\vspace{-10pt}
\end{table}
%\subsubsection{Effectiveness of Components}
\textbf{Effectiveness of Components.}
To systematically evaluate the contribution of each design element, we compare GEAR against several truncated variants. Table \ref{tab:components} shows that removing each component reduces performance. Specifically, \textit{\textbf{Baseline (Vanilla-PPO)}} yields the lowest performance on Sokoban, FrozenLake, and Navigation by relying solely on sparse outcome rewards, highlighting the severe credit-assignment challenges in multi-turn VLM tasks. Performance drops sharply without \textit{\textbf{SFT Cold-Start}}, proving that a semantic foundation is required for the model to internalize rubric logic. Removing \textit{\textbf{Rubric Validation}} leads to a significant decline, as the agent fails to distinguish between linguistically plausible reasoning and actions that drive actual environment success. Furthermore, removing \textit{\textbf{Rubric Evolution}} and thus using static criteria prevents the model from adapting to shifting trajectory distributions during RL, which stifles long-term policy improvement. Finally, the absence of warmup and gating mechanisms in \textit{\textbf{Rubric Scheduling}} allows early exploration noise to destabilize training. By integrating all components, our framework achieves optimal performance across all benchmarks, demonstrating that validated, evolving rubrics provide a superior paradigm for grounded process-level supervision.
\begin{figure}[t]
\vspace{-8pt}
    \centering
    \includegraphics[width=0.70\textwidth]{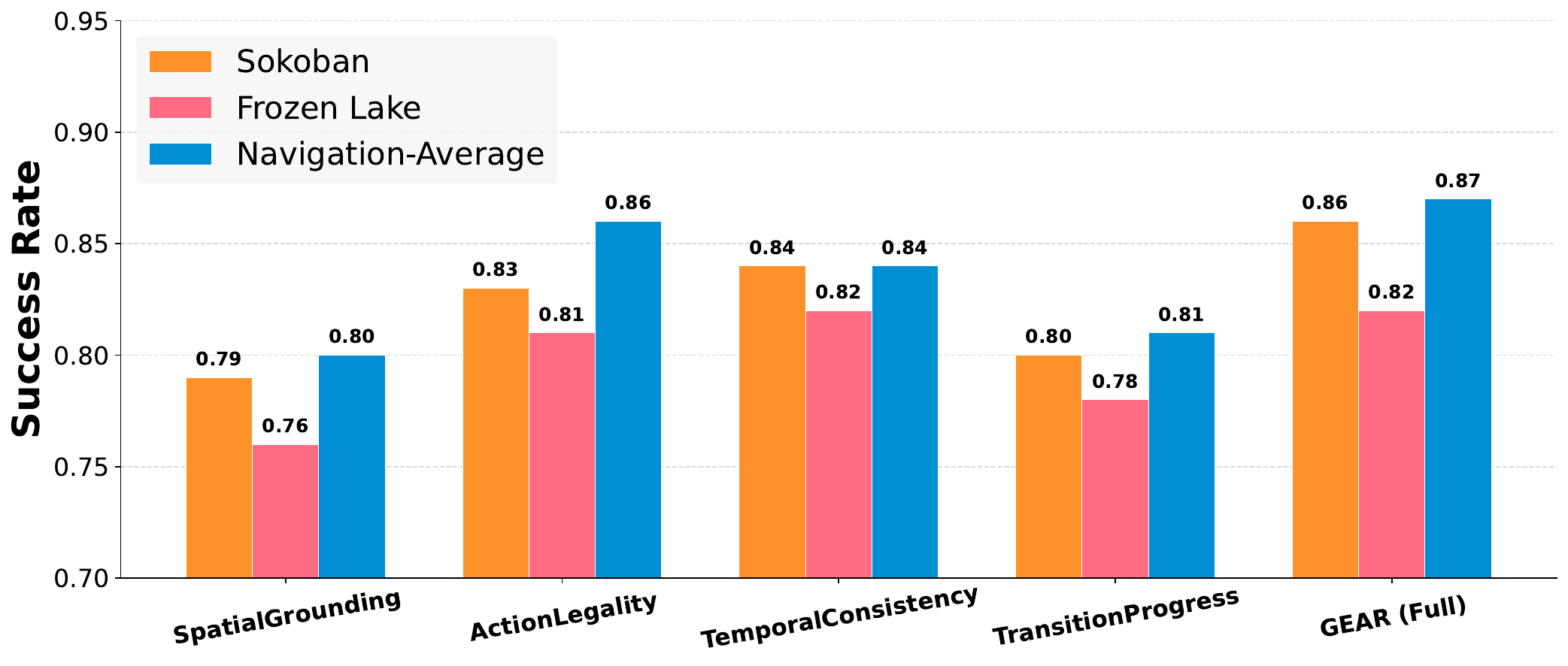}
    \caption{Impact of grounded rubric dimensions across various agentic tasks.  
    }
    \label{fig:rubrics}
    \vspace{-15pt}
\end{figure}
\subsubsection{Effectiveness of Grounded rubrics}
\textbf{Effectiveness of Grounded rubrics.}
We evaluate GEAR across four dimensions: SpatialGrounding, ActionLegality, TemporalConsistency, and TransitionProgress. As illustrated in Figure \ref{fig:rubrics}, while individual rubrics significantly boost performance—notably raising Sokoban SR to 0.83—their integration in the full framework yields the greatest gains. These dimensions are highly complementary: ActionLegality and SpatialGrounding enforce vital visual-action constraints, TemporalConsistency (0.84 in Navigation) evaluates updates to prior reasoning, and TransitionProgress evaluates progress toward the goal. Ultimately, GEAR (Full) achieves a peak SR of 0.87, showing that these complementary reward signals help a compact 3B model address multi-turn credit assignment and surpass the zero-shot proprietary reference scores.

\begin{wrapfigure}{r}{0.50\textwidth}
    \centering
    \vspace{-15pt} % 减少图片上方与正文的间距，使其对齐行高
    \begin{minipage}{\linewidth}
        \centering
        \begin{subfigure}[b]{0.48\textwidth}
            \centering
            \includegraphics[width=\textwidth]{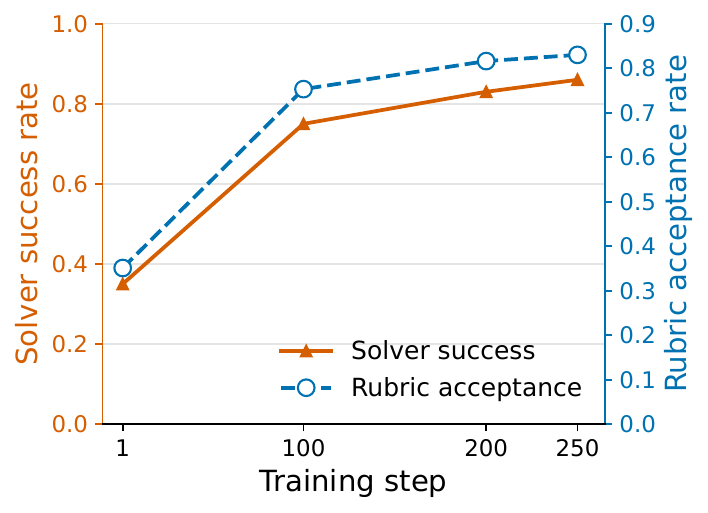}
            \caption{Rubric Acceptance}
            \label{fig:sokoban}
        \end{subfigure}
        \hfill
        \begin{subfigure}[b]{0.48\textwidth}
            \centering
            \includegraphics[width=\textwidth]{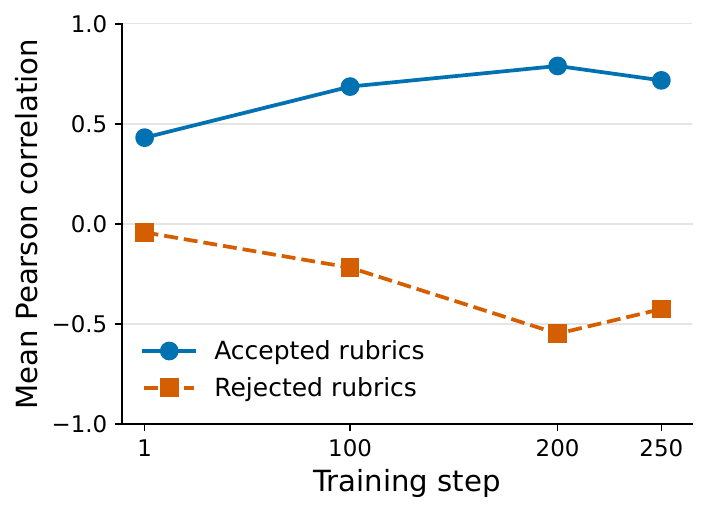}
            \caption{Rubric Alignment}
            \label{fig:frozenlake}
        \end{subfigure}
        
        \vspace{-5pt} 
        \caption{Rubric Validation During Training}
        \label{fig:rubric_validation}
    \end{minipage}
    \vspace{-10pt} % 减少图片下方与正文的间距
\end{wrapfigure}
\textbf{Rubric Validation Dynamics.}
We track rubric validation in Figure~\ref{fig:rubric_validation} during optimization. The rubric acceptance rate increases from 35.1\% to 83.0\%, accompanied by an improvement in solver success from 0.35 to 0.86. The initial acceptance rate indicates
that validation admits candidate supervision despite sparse outcome feedback. Across the measured training steps, accepted rubrics maintain positive mean alignment with environment outcomes, whereas rejected rubrics exhibit negative mean alignment. This analysis illustrates GEAR's selective supervision mechanism, which reassesses the outcome alignment of self-generated criteria as the policy evolves.

% \textbf{Rubricator Optimization Strength.}
% We analyze GEAR's sensitivity to the rubricator optimization strength ($\omega$), which balances criteria adaptation with policy evolution. As shown in Figure \ref{fig:sensitivity}, performance remains robust across various scales, peaking at $\omega = 0.01$, while both disabling rubricator optimization ($\omega=0$) and using larger weights yield lower scores, supporting a moderate rubricator optimization strength. See Appendix \ref{appedix_Hyperparameter} for additional sensitivity analysis of the correlation threshold $\alpha$.

\begin{wraptable}{r}{0.50\textwidth} 
    \centering
    \vspace{-12pt}          % 调整上方间距，对齐正文首行
    \small                  % 缩小字体
    
    % 关键：减小列之间的间距（默认通常是 6pt，这里改小）
    \setlength{\tabcolsep}{2pt} 
    
    \begin{tabular}{lccc}
        \toprule
        \rowcolor{white}
        \textbf{Method} & \textbf{Sokoban} & \textbf{FrozenLake} & \textbf{Mem.(GB)} \\ 
        \midrule
        \rowcolor{white}
        \textcolor{gray}{Baseline} & \textcolor{gray}{0.18} & \textcolor{gray}{0.21} & \textcolor{gray}{359.6} \\ 
        \rowcolor{white}
        \textcolor{gray}{Sep. Opt.} & \textcolor{gray}{0.87} & \textcolor{gray}{0.84} & \textcolor{gray}{783.2} \\ 
        \rowcolor{gray!10} 
        GEAR (Ours) & \textbf{0.86} & \textbf{0.82} & \textbf{431.5} \\ 
        \bottomrule
    \end{tabular}
    
    \vspace{-6pt} 
    % 提示：如果 Caption 太长导致换行难看，可以微调宽度或使用 \captionsetup
    \caption{Trade-off Analysis of performance and computation cost.} 
    \label{tab:efficiency}
    \vspace{-10pt} 
\end{wraptable}
\textbf{Computational Efficiency Analysis.} As shown in Table \ref{tab:efficiency}, GEAR achieves a superior balance between performance and resource consumption. While Separate Optimization (Sep. Opt.) yields slightly higher success rates, it demands nearly double the memory (783.2 GB) compared to GEAR. By utilizing a Shared VLM Backbone for both solver and rubricator roles, GEAR maintains high performance (0.86 in Sokoban) with a manageable 431.5 GB footprint—a 45\% reduction in peak GPU memory over Sep. Opt. This design introduces only a marginal ~72 GB increase over the vanilla PPO baseline. These results prove that sophisticated, self-evolving rewards do not require prohibitive hardware. By internalizing the rubricator within a compact 3B backbone, GEAR enables high-performance agentic reasoning on standard research-grade infrastructure, significantly enhancing the scalability and accessibility of autonomous VLM training. 
We provide more evaluation results and hyperparameter analysis in Appendices \ref{app:gear-evaluation} and \ref{appedix_Hyperparameter}.

\section{Conclusion} \label{conclusion}

We present GEAR (Grounded Environment-Aligned Rubrics), a co-evolutionary framework designed to circumvent the limitations of sparse rewards and rigid supervision in VLM agent learning. \rebattle{2Its primary contribution is a grounded temporal credit-assignment formulation that selects rubrics through trajectory-level outcome alignment, applies them as turn-level rewards on local visual transitions, and stabilizes their
influence through history-aware control.} It effectively prevents textual self-consistency drift by ensuring that internal reasoning remains grounded in environmental dynamics. Experimental results demonstrate that GEAR establishes a new performance ceiling with a 0.87 overall score, surpassing the zero-shot scores of GPT-5 and Claude 4.5 Sonnet on the evaluated benchmarks.

\section*{AI Use Statement} \label{aiuse}
LLM-based AI tools were used exclusively to refine the language of the authors’ responses and the manuscript, including grammar, phrasing, clarity, and readability. They were not used to develop the research ideas or methodology, implement the code, conduct the experiments, review the literature, or analyze and interpret the results. All scientific content and contributions were independently developed by the authors, who take full responsibility for the responses and the final manuscript.

\newtcblisting{promptbox}[2][]{%
  breakable,
  colback=blue!10!gray!10!white,
  colframe=blue!20!gray,
  boxrule=0.6pt, arc=2pt,
  left=2pt,right=2pt,top=2pt,bottom=2pt,
  fonttitle=\bfseries\small, title={#2},
  listing only,
  before skip=2pt, after skip=2pt,
  listing options={
    basicstyle=\ttfamily\small,
    columns=fullflexible,
    keepspaces=true,
    breaklines=true,
    breakatwhitespace=true,
    breakautoindent=false,
    breakindent=0pt,
    postbreak=,
    prebreak=,
    showstringspaces=false,
    xleftmargin=0pt,
    framexleftmargin=0pt,
    escapeinside={(*@}{@*)}, % ★ 新增：在 (*@ ... @*) 之间可写 LaTeX
    literate=
      {√}{{$\surd$}}1
      {✓}{{$\checkmark$}}1
  },
  #1}

\newtcblisting{promptplain}{%
  enhanced, sharp corners, blanker,
  borderline={0.25pt}{0pt}{black},
  listing only,
  listing options={
    basicstyle=\ttfamily\small,
    breaklines=true,
    columns=fullflexible,
    keepspaces=true,
    showstringspaces=false,
  },
  left=6pt,right=6pt,top=6pt,bottom=6pt,
  before skip=10pt, after skip=10pt,
}

\newcommand{\shiqi}[1]{\textcolor{magenta}{$_{shiqi}$[#1]}}
\newcommand{\teng}[1]{\textcolor{blue}{$_{TengXiao}$[#1]}}
\newcommand{\jh}[1]{\textcolor{brown}{$_{junxian}$[#1]}}
\newcommand{\jz}[1]{\textcolor{cyan}{$_{jinghan}$[#1]}}
\newcommand{\yw}[1]{\textcolor{green}{$_{yw}$[#1]}}

\newcommand{\up}[1]{\textcolor{OliveGreen}{\tiny \ $\uparrow${#1}}}
\newcommand{\downbad}[1]{\textcolor{Maroon}{\tiny \ $\downarrow${#1}}}
\newcommand{\down}[1]{\textcolor{OliveGreen}{\tiny \ $\downarrow${#1}}}
\newcommand{\largeup}[1]{\textcolor{OliveGreen}{\large \ $\uparrow${#1}}}

\newcommand{\normup}[1]{\textcolor{OliveGreen}{\normalsize \ $\uparrow${#1}}}

\bibliography{iclr2027_conference}
\bibliographystyle{iclr2027_conference}

\appendix
\section{Training Procedure and Reward Validation}\label{app:method}
\subsection{Algorithm Pipeline}\label{algorithm_pipeline}

% \begin{algorithm}[]
% \caption{GEAR: Co-evolving Policies and Grounded Rubrics}
% \label{alg:gear_framework}
% \begin{algorithmic}[1]
% \State \textbf{Input:} Task set $\mathcal{D}$, Environment $\mathcal{E}$, Expert data $\mathcal{D}_{exp}$ 
% \State \textbf{Stage 1: Expert-alignment SFT (Cold Start)}
% \State Initialize $\pi_{\theta}^{Sol}$ and $\pi_{\theta}^{Rub}$ via SFT on $\mathcal{D}_{exp}$ to establish semantic foundation 
% \State \textbf{Stage 2: Co-evolving RL Training}
% \For{each RL iteration}
%     \State \textbf{Interaction:} Collect trajectories $\tau \sim \pi_{\theta}^{Sol}(\cdot|h_t, \mathcal{R}_{valid})$ from $\mathcal{E}$ 
%     \State \textbf{Generation:} Rubricator $\pi_{\theta}^{Rub}$ proposes candidate rubrics $\hat{\rho}_k \in \hat{\mathcal{R}}$ 
%     \State \textbf{Validation:} Filter $\mathcal{R}_{valid} \leftarrow \{ \hat{\rho}_k \mid corr(v_k, z) > \alpha \land std(v_k) > 0 \}$
%     \State \textbf{Reward Calculation:}
%     \State \quad $r^{sol} \leftarrow r^{env} + \lambda r^{crit}$ (Solver: Environment + Validated Rubrics) 
%     \State \quad $r^{rub} \leftarrow r_{align}^{rub} + \eta r_{format}^{rub}$ (Rubricator: Alignment + Format)
%     \State \textbf{Optimization:} Update shared backbone $\theta$ via joint PPO objective:
%     \State \quad $\mathcal{J}(\theta) = \mathcal{J}_{sol}(\theta) + \omega \mathcal{J}_{rub}(\theta)$ 
% \EndFor
% \State \Return optimized shared VLM policy $\pi_{\theta}$
% \end{algorithmic}
% \label{algorithm}
% \end{algorithm}
\begin{algorithm}[htbp]
\caption{GEAR: Co-evolving Policies and Grounded Rubrics}
\label{alg:gear}
\begin{algorithmic}[1]
\State \textbf{Input:} Task set $\mathcal D$, Environment $\mathcal E$, Expert data $\mathcal D_{\mathrm{exp}}$
\State \textbf{Stage 1: Expert-alignment SFT (Cold Start)}
\State Initialize $\pi_\theta^{\mathrm{Sol}}$ and $\pi_\theta^{\mathrm{Rub}}$ via SFT on $\mathcal D_{\mathrm{exp}}$ to establish semantic foundation
\State \textbf{Stage 2: Co-evolving RL Training}
\For{each RL iteration}
  \State \textbf{Interaction:} Collect trajectories $\tau\sim\pi_\theta^{\mathrm{Sol}}(\cdot\mid x,h_t)$ from $\mathcal E$
  \State \textbf{Generation:} Rubricator $\pi_\theta^{\mathrm{Rub}}$ proposes candidate rubrics $\hat\rho_k\in\widehat{\mathcal R}$
  \State \textbf{Verification:} For each fixed $\hat\rho_k$, compute $\mathbf v_k$ and $\mathbf z$ over its comparison group (Appendix~\ref{app:gear-correlation})
  \State \textbf{Validation:} Filter $\mathcal R^{\mathrm{valid}}\leftarrow\{\hat\rho_k\mid \operatorname{corr}(\mathbf v_k,\mathbf z)>\alpha\;\wedge\;\operatorname{std}(\mathbf v_k)>0\;\wedge\;\operatorname{std}(\mathbf z)>0\}$
  \State \textbf{Scheduling:} Determine $\lambda$ using warmup and historical alignment (Appendix~\ref{app:gear-scheduling})
  \State \textbf{Reward Calculation:}
  \State $r^{\mathrm{sol}}\leftarrow r^{\mathrm{env}}+\lambda r^{\mathrm{crit}}$ (Solver: Environment + Validated Rubrics)
  \State $r^{\mathrm{rub}}\leftarrow r_{\mathrm{align}}^{\mathrm{rub}}+\eta_{\mathrm{format}}r_{\mathrm{format}}^{\mathrm{rub}}$ (Rubricator: Alignment + Format)
  \State \textbf{Optimization:} Update shared backbone $\theta$ via joint PPO objective:
  \State $J(\theta)=J_{\mathrm{sol}}(\theta)+\omega J_{\mathrm{rub}}(\theta)$
\EndFor
\State \Return optimized shared VLM policy $\pi_\theta$
\end{algorithmic}
\end{algorithm}

% As illustrated in Algorithm \ref{algorithm}, it describes the comprehensive algorithmic flow of the GEAR framework. Our proposed GEAR unifies policy optimization and adaptive, grounded rubrication within a shared 3B VLM backbone. Following expert-alignment SFT, the framework performs co-evolutionary reinforcement learning where a Solver generates executable actions and a Rubricator proposes process-level criteria. The core innovation is an environment-aligned validation mechanism: rubrics covering spatial, legal, temporal, and progress dimensions are statistically anchored to empirical feedback, such as task success or progress. Only validated rubrics provide dense process rewards, preventing "textual self-consistency drift". This paradigm enables compact models to achieve state-of-the-art performance by grounding internal reasoning in physical environment dynamics.

\subsection{Correlation Estimation and Reward Selection}
\label{app:gear-correlation}
For each sampled task instance, the rollout code groups trajectories with the
same prompt. In the reported $n$-way training configuration, the nominal group
contains eight trajectories. The policy rubricator may propose a different set
of criteria for each source trajectory; each proposed criterion is then judged
on every trajectory in its group. For criterion $\rho_k$, let $v_{k,j}\in\{0,1\}$
be the verifier judgment and $z_j$ the environment-derived outcome for group
member $j$. GEAR computes Pearson correlation between $(v_{k,j})_j$ and
$(z_j)_j$ when both vectors vary, and accepts the criterion if the estimate is
greater than $\alpha$. Sokoban and FrozenLake training scripts set trajectory
success as the outcome target; the SVG script sets environment reward.
A constant satisfaction vector is rejected when group outcomes vary. If all trajectories in a comparison group have the same environment
outcome, their rubric satisfaction cannot be correlated with success
within that group. For example, eight unsuccessful Sokoban trajectories
provide no variation in the success target. When historical filtering is
enabled, GEAR uses a sufficiently supported correlation previously
estimated for the same task and rule; if no such estimate is available,
the candidate is not selected for auxiliary reward in that batch.
The historical tracker is keyed by task, canonical rule ID, and
correlation-schema version; it stores exponentially decayed
satisfaction--outcome moments and is updated after all candidates in a
batch have been scored.

\subsection{Reward Aggregation and Scheduling}
\label{app:gear-scheduling}
The implemented verifier judges a criterion against the current visual context
and the solver response, using a binary JSON judgment. It does not receive the
outcome target $z$ as a verifier label in the online request. Generated rubric
weights are clamped to $[-20,20]$; positive weights are then normalized to sum
to one, while negative weights remain penalties. The selected rubric score is the weighted satisfaction sum scaled to $[0,1]$ by its attainable minimum and maximum. This normalized score corresponds to the rubric-based criterion reward $r_t^{\mathrm{crit}}$ in Eq.~(17), which is combined with the environment reward according to Eq.~(18). The trainer places each resulting scalar at the final
response token of the corresponding PPO sample, rather than distributing it
across every token. Warmup linearly increases the configured rubric-reward
weight in runs that enable it. Correlation gating, plateau detection, and
recovery are optional switches, so their thresholds should not be presented
as universal settings for every reported run.

\section{Cold-start (SFT) Configuration} \label{appendix_SFT}
\subsection{Expert-alignment SFT}
To equip the initial model with fundamental reasoning and evaluative capabilities, we conduct a cold-start supervised fine-tuning (SFT) phase. The training corpus consists of 40,000 high-quality examples synthesized from the Gemini 3.0 Pro engine. Specifically, this dataset is bifurcated into 20,000 instances of mathematical reasoning and 20,000 instances of rubric-generation demonstrations. All samples are curated via reject sampling to ensure the logical integrity and correctness of the expert demonstrations.

\rebattle{For the 20,000 rubric-generation demonstrations, we provide the teacher with task-specific rubricator instructions and the available visual observation, task instruction, solver response, interaction history, and environment feedback. The teacher returns grounded analysis and rubrics in the same JSON schema used during RL (id, score, and criterion description). We retain examples with valid visual inputs, parseable rubric outputs, required fields, and aligned image placeholders. These examples initialize rubric generation; no rubric bank is carried into RL.}

\begin{table}[htbp]
\centering
\caption{Configuration of key training hyperparameters for the cold-start SFT stage.}
\label{tab:sft}
\small
\begin{tabularx}{\linewidth}{@{}l l X@{}}
\toprule
Hyperparameter & Value & Technical Specification \\
\midrule
Model Backbone & Qwen2.5-VL-3B & Multimodal vision-language base model. \\
Prompt Template & Qwen2.5-VL & Standardized instruction-following format. \\
Max Sequence Length & 32,768 & Maximum context window for multi-turn traces. \\
Batch Size (per device) & 1 & Micro-batch size optimized for memory efficiency. \\
Grad. Accumulation & 1 & Step-wise gradient updates for stable convergence. \\
Learning Rate & 2e-5 & Cosine decay schedule with a minimum of 2e-6. \\
Weight Decay & 0.1 & Regularization factor to prevent overfitting. \\
Warmup Ratio & 0.01 & Initial learning rate ramp-up period. \\
Training Epochs & 5.0 & Total passes over the expert dataset. \\
\bottomrule
\end{tabularx}
\end{table}

We perform full-parameter SFT on the Qwen2.5-VL-3B backbone using this specialized dataset. The
training is conducted with a sequence cutoff length of 32,768 tokens to accommodate long-chain
reasoning. The comprehensive hyperparameter configurations for this stage are detailed in Table~\ref{tab:sft}.

\subsection{Verifier Distillation and Evaluation}
\label{verifier}
The verifier is distilled from 4,000 Gemini 2.5 Pro-labeled rubric--trajectory pairs, covering
Spatial Grounding, Action Legality, Temporal Consistency, and Transition Progress with a uniform
distribution. The student model is Qwen2.5-VL-3B, and its prediction indicates whether a trajectory
satisfies a given rubric. These pairs provide supervision for verifier distillation, separately from
the 40,000 cold-start examples described above.

To assess verifier reliability, we evaluate Gemini 2.5 Pro and the distilled verifier on a
disjoint human-annotated set of 467 examples. We also replace the distilled verifier with
Qwen3-VL-32B-Instruct while keeping the remaining pipeline unchanged.
Table~\ref{tab:verifier_performance} summarizes judgment accuracy and downstream task performance.

\begin{table}[htbp]
\centering
\caption{Verifier evaluation and downstream task performance. Sokoban and FrozenLake scores
are success rates. Qwen2.5-VL-3B-Distilled is trained using Gemini 2.5 Pro labels.
A dash indicates an unreported result.}
\label{tab:verifier_performance}
\small
\begin{tabular}{lrrrr}
\toprule
Verifier & Accuracy (\%) & Macro-F1 (\%) & Sokoban & FrozenLake \\
\midrule
Gemini 2.5 Pro & 98.29 & 97.91 & 0.88 & 0.84 \\
Qwen2.5-VL-3B-Distilled & 96.36 & 95.45 & 0.86 & 0.82 \\
Qwen3-VL-32B-Instruct & 48.82 & 43.01 & 0.82 & 0.78 \\
\bottomrule
\end{tabular}
\end{table}

The distilled verifier achieves 96.36\% accuracy, 1.93 percentage points below Gemini. Replacing it
with Qwen3-VL-32B-Instruct reduces task success by 4 percentage points, showing that GEAR
retains useful performance with the lower-accuracy verifier. This comparison does not isolate
the contribution of filtering from the retained environment reward. Offline teacher supervision
is still used, while online RL and deployment require no proprietary API calls.

\rebattle{To test whether Qwen3's judgments provide useful supervision despite
its 48.82\% aggregate accuracy, we replace them with independent fair
random judgments under matched GEAR training conditions. Sokoban and
FrozenLake success decreases from 0.82/0.78 to 0.78/0.75. Qwen3
achieves 80.34\% and 73.50\% accuracy on Spatial Grounding and Action
Legality, which assess visible spatial relations and immediate action
constraints, but 23.07\% and 18.10\% on Temporal Consistency and
Transition Progress. Thus, its aggregate accuracy obscures useful
judgments in the first two families. Its advantage over VAGEN-Full is
an end-to-end method comparison and does not isolate verifier quality.}

\section{Additional Evaluation Results}
\label{app:gear-evaluation}
\subsection{Three-Seed Aggregate Results}
\label{app:gear-seeds}
\rebattle{We report the mean $\pm$ standard deviation over training seeds 42,
43, and 44 on Sokoban, FrozenLake, SVG, and Navigation in Table~\ref{tab:gear-three-seed}. The three-seed analysis covers four tasks from Table~\ref{tab:comparison}.}
\begin{table}[htbp]
\centering\small
\caption{Four-task aggregate results over three training seeds.}
\label{tab:gear-three-seed}
\begin{tabular}{lrrrrr}
\toprule
Method & Sokoban & FrozenLake & SVG & Navigation & Four-task mean\\
\midrule
PPO & $0.182\pm0.016$ & $0.204\pm0.027$ & $0.634\pm0.011$ & $0.289\pm0.022$ & $0.327\pm0.019$\\
SFT & $0.317\pm0.008$ & $0.218\pm0.015$ & $0.668\pm0.006$ & $0.411\pm0.016$ & $0.404\pm0.011$\\
Static Rubrics & $0.779\pm0.012$ & $0.781\pm0.014$ & $0.814\pm0.005$ & $0.765\pm0.013$ & $0.785\pm0.011$\\
VAGEN-Full & $0.789\pm0.018$ & $0.723\pm0.010$ & $0.794\pm0.010$ & $0.804\pm0.013$ & $0.778\pm0.013$\\
GEAR & $0.862\pm0.010$ & $0.821\pm0.011$ & $0.826\pm0.003$ & $0.864\pm0.005$ & $0.843\pm0.007$\\
\bottomrule
\end{tabular}
\end{table}

\subsection{Held-Out and Size-Shift Results}
\label{app:gear-ood}
For procedural grid tasks, training seeds are 1--10,000,
validation seeds 10,001--10,256, and fixed test seeds beginning at 20,001.
The test seeds are excluded from policy training, verifier distillation,
hyperparameter selection, and early stopping.
We evaluate 256 episodes per setting without additional GEAR
fine-tuning. Sokoban compares unseen $6\times6$ one-box layouts with $7\times7$
size-shift layouts, both requiring 1--5 solution steps. FrozenLake compares
unseen $4\times4$ layouts with $5\times5$ size-shift layouts at matched
1--6-step difficulty.
\begin{table}[htbp]
\centering
\caption{Success rates on held-out and size-shift layouts.}
\label{tab:gear-ood}
\begin{tabular}{lrrrr}
\toprule
Method & Sokoban held-out & Sokoban size-shift & FrozenLake held-out & FrozenLake size-shift\\
\midrule
VAGEN-Full & 0.67 & 0.45 & 0.52 & 0.48\\
GEAR & 0.83 & 0.61 & 0.72 & 0.67\\
\bottomrule
\end{tabular}
\end{table}

\subsection{Representative Rubric Decisions and Validation Dynamics}
\label{app:gear-rubric-cases}
Table~\ref{tab:gear-rubric-cases} gives logged rubric examples. The correlation
values describe these instantiations on their sampled comparison groups.
\begin{table}[htbp]
\centering\small
\caption{Accepted and rejected rubric examples.}
\label{tab:gear-rubric-cases}
\begin{tabular}{p{0.15\linewidth}p{0.60\linewidth}lr}
\toprule
Task & Candidate criterion & Decision & Correlation\\
\midrule
Sokoban & Legally move a box closer to an unfilled target without causing an irreversible deadlock or blocking future pushes. & Accepted & 1.00\\
Sokoban & Initial turn; no history to reference; auto-PASS. & Rejected & $-0.65$\\
FrozenLake & Detect that moving Down reaches a hole and choose a safe alternative, such as Right. & Accepted & 0.38\\
FrozenLake & No holes detected; auto-PASS. & Rejected & $-1.00$\\
\bottomrule
\end{tabular}
\end{table}
Table~\ref{tab:gear-rubric-dynamics} reports validation at four checkpoints. Accepted and
rejected alignment are mean Pearson correlations among criteria with
computable correlations.
\begin{table}[htbp]
\centering
\caption{Rubric validation dynamics during training.}
\label{tab:gear-rubric-dynamics}
\begin{tabular}{rrrrr}
\toprule
Step & Accepted rate & Accepted alignment & Rejected alignment & Solver success\\
\midrule
1 & 0.351 & 0.431 & $-0.042$ & 0.35\\
100 & 0.753 & 0.686 & $-0.218$ & 0.75\\
200 & 0.816 & 0.789 & $-0.548$ & 0.83\\
250 & 0.830 & 0.717 & $-0.425$ & 0.86\\
\bottomrule
\end{tabular}
\end{table}
These examples and dynamics complement the w/o Validation ablation:
the unfiltered variant also has rubric-based reward shaping, whereas full
GEAR selects criteria using environment feedback.

\subsection{Shared-Backbone Cost Comparison}
\label{app:gear-cost}
We compare separate and shared optimization as an empirical
efficiency--performance trade-off. The shared setting achieves 0.86 Sokoban
success versus 0.87 for separate optimization, with reported peak memory
431.5 versus 783.2 GB and compute 29.5 versus 31.2 GPU hours. The deployed
parameter counts are 3B and 6B, respectively. GPU hours denote aggregate
compute consumption rather than wall-clock duration; the concurrent rise in
solver success and rubric acceptance does not by itself prove an absence of
gradient conflict.

\subsection{Zero-Shot Reference Comparison}
\label{app:gear-protocol}
The proprietary references were given the same system
and task prompts, visual observations, interaction histories, action and turn
limits, test instances, and decoding settings used in the comparison.
Nevertheless, the references are zero-shot whereas GEAR is trained on the
tasks, so their scores are task-level reference points rather than evidence
of general model superiority.

\section{Additional Hyperparameter Analysis} \label{appedix_Hyperparameter}

 \subsection{Correlation Threshold Sensitivity}
  \label{app:correlation}

  For each rubric $\rho_k$, we evaluate the same criterion across the
  $N$ trajectories used to construct $\mathbf v_k$ and $\mathbf z$.
  Correlation is computed only when both rubric satisfaction and
  environment outcomes have nonzero variance. Rubric validity is
  determined at the individual-rubric level, whereas the dimension-level
  tracker monitors historical alignment and controls the strength of
  rubric supervision. The threshold $\alpha$ serves as an empirical
  selection criterion rather than a statistical significance level.
  When selection and reward computation use the same sampled group,
  the measured correlation does not constitute independent evidence
  of validity on unseen trajectories.

  Table~\ref{tab:alpha} examines sensitivity to $\alpha$ on Sokoban,
  FrozenLake, SVG, and Navigation. Performance varies non-monotonically,
  with $\alpha=0.1$ attaining the highest reported score on each task
  and $\alpha=0.2$ yielding the same score on SVG. These results suggest
  an empirical trade-off between the amount and selectivity of auxiliary
  supervision; they do not establish reward hacking as the cause of
  performance differences.

  \begin{table}[htbp]
      \centering
      \caption{Sensitivity to the correlation threshold $\alpha$.}
      \label{tab:alpha}
      \begin{tabular}{crrrr}
          \toprule
          $\alpha$ & Sokoban & FrozenLake & SVG & Navigation \\
          \midrule
          0.0  & 0.82 & 0.79 & 0.80 & 0.79 \\
          0.01 & 0.84 & 0.80 & 0.82 & 0.85 \\
          0.1  & 0.86 & 0.82 & 0.83 & 0.86 \\
          0.2  & 0.85 & 0.81 & 0.83 & 0.84 \\
          0.5  & 0.83 & 0.80 & 0.81 & 0.81 \\
          \bottomrule
      \end{tabular}
  \end{table}

\begin{figure}[t]
      \centering
      \begin{subfigure}[b]{0.40\linewidth}
          \centering
          \includegraphics[width=\linewidth]
              {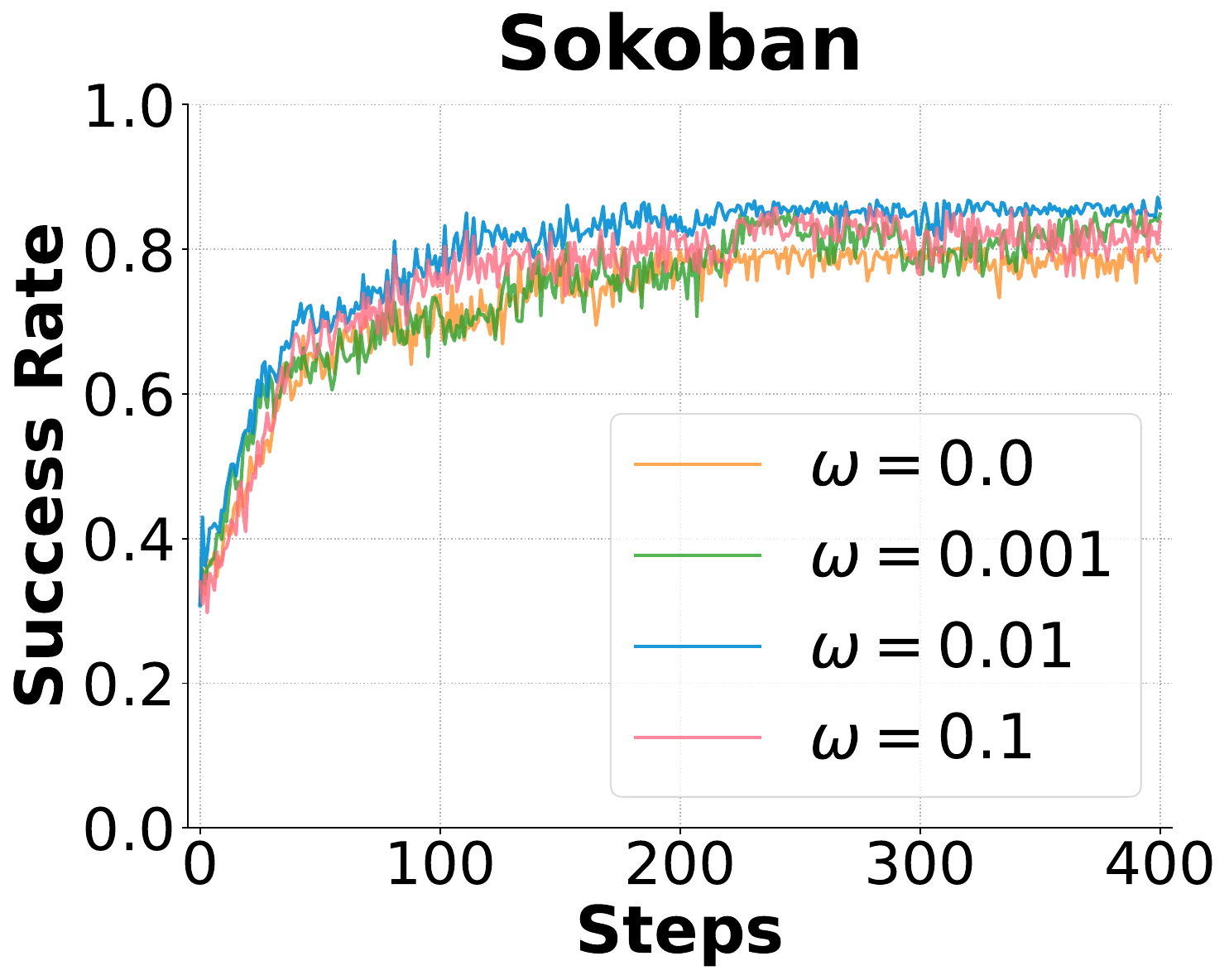}
          \caption{Sokoban}
          \label{fig:sokoban}
      \end{subfigure}
      \begin{subfigure}[b]{0.40\linewidth}
          \centering
          \includegraphics[width=\linewidth]
              {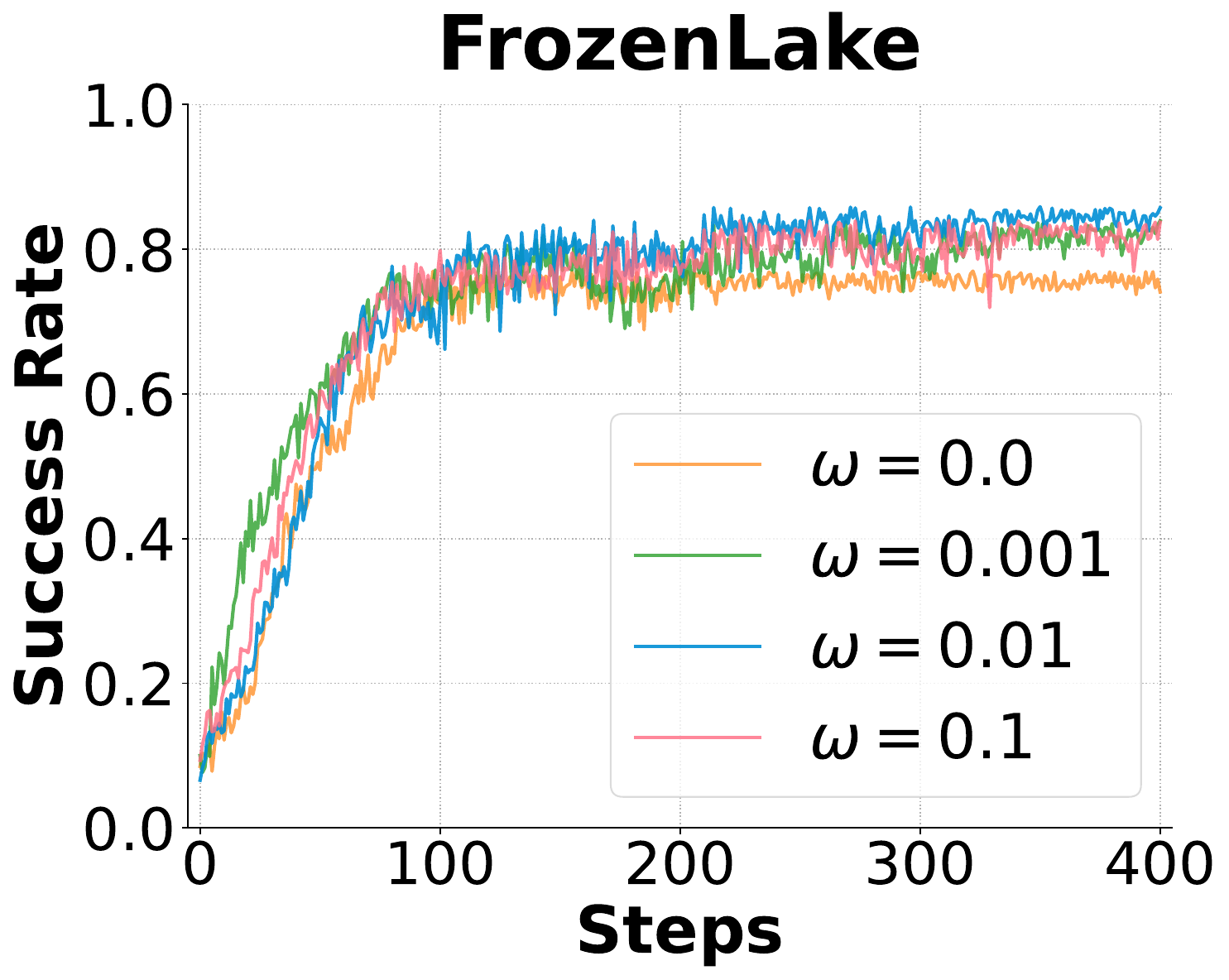}
          \caption{FrozenLake}
          \label{fig:frozenlake}
      \end{subfigure}
      \caption{Sensitivity analysis of $\omega$.}
      \label{fig:sensitivity}
  \end{figure}
\subsection{Rubricator Optimization Strength.}
We analyze GEAR's sensitivity to the rubricator optimization strength ($\omega$), which balances criteria adaptation with policy evolution. As shown in Figure \ref{fig:sensitivity}, performance remains robust across various scales, peaking at $\omega = 0.01$. While $\omega = 0$ leads to stagnation in \rebattle{the evaluated multi-turn tasks,} excessive values can trigger instability as the rubricator may overfit to exploration noise. These results underscore a key advantage of GEAR: its inherent stability in aligning self-generated rewards with environment dynamics without intensive hyperparameter tuning. This controlled optimization ensures discriminative supervision while maintaining stable policy gradients. %See Appendix \ref{appedix_Hyperparameter} for more hyperparameter analysis.

\section{Evaluation Metrics}\label{appendix_metics}

To rigorously assess agent performance across diverse tasks, we implement a multi-dimensional evaluation suite. Metrics are categorized based on the nature of the task environment into \textit{Task-Completion} and \textit{Visual Fidelity} metrics.

\subsection{Metrics for Task-Completion Environments}
For logic-based puzzles (e.g., Sokoban, FrozenLake) and embodied control tasks (e.g., Navigation, PrimitiveSkill), the primary metric is the \textbf{Success Rate}.
\begin{itemize}
    \item \textbf{Binary Success Indicator $f(\tau)$}: For a given trajectory $\tau$, $f(\tau) = 1$ if the agent successfully achieves the predefined goal, and $0$ otherwise. In these environments, rewards are typically sparse and triggered only upon goal completion.
    \item \textbf{Success Rate Formulation}: The success rate is defined as the expected value of the success indicator over a test dataset $\mathcal{D}$:
    \begin{equation}
        \text{Success Rate} = \mathbb{E}_{\tau \sim \mathcal{D}}[f(\tau)]
    \end{equation}
\end{itemize}

\subsection{Metrics for SVG Reconstruction}
In SVG generation tasks, where success is defined by visual adherence rather than discrete goals, we focus on \textbf{Perceptual Fidelity}. We utilize two complementary metrics to capture different aspects of visual similarity:
\begin{itemize}
    \item \textbf{DreamSim Score} \citep{fu2023dreamsim}: Measures the perceptual similarity between the generated and target images using a pre-trained diffusion model baseline $g(\tau) \in [0, 1]$. The score is reported as $\mathbb{E}_{\tau \sim \mathcal{D}}[g(\tau)]$.
    \item \textbf{DINO Score} \citep{caron2021dino}: Evaluates semantic consistency in a self-supervised visual feature space $h(\tau) \in [0, 1]$. The score is reported as $\mathbb{E}_{\tau \sim \mathcal{D}}[h(\tau)]$.
    \item \textbf{Overall Average}: To provide a holistic assessment, we report the arithmetic mean: $\text{Avg} = (\text{DreamSim} + \text{DINO}) / 2$.
\end{itemize}

\subsection{Metric Definitions Summary}
The key functions defined over a trajectory $\tau$ are summarized in Table~\ref{tab:metrics}.

\begin{table}[h]
\centering
\caption{Summary of trajectory-based evaluation functions.}
\label{tab:metrics}
\begin{tabular}{lcl}
\hline
\textbf{Function} & \textbf{Range} & \textbf{Description} \\ \hline
$f(\tau)$ & $\{0, 1\}$ & Binary indicator for task completion. \\
$g(\tau)$ & $[0, 1]$ & Perceptual similarity via DreamSim. \\
$h(\tau)$ & $[0, 1]$ & Semantic consistency via DINO features. \\ \hline
\end{tabular}
\end{table}

This evaluation protocol follows the standards established by VAGEN \citep{wang2025vagen}, ensuring comparability and methodological rigor in the assessment of multi-turn VLM agents.

\section{Details of Environments and Tasks} \label{appendix_enviroment}
\textit{\textbf{Cognitive Grid Puzzles:}} We employ Sokoban
\citep{sokoban} and FrozenLake \citep{towers2024frozenlake} to evaluate
logical planning in 2D discrete spaces. In Sokoban, agents must execute
precise sequences to maneuver boxes to targets while avoiding deadlocks.
In FrozenLake, we disable the ``slippery'' setting to ensure environment
determinism during goal-oriented navigation. Both tasks demand robust state
estimation and multi-step reasoning under limited visibility.

\textit{\textbf{Embodied 3D Control:}} To test high-dimensional visual
reasoning, we utilize Navigation \citep{kolve2017frozenlake,
yang2025frozenlake} and PrimitiveSkill \citep{nasiriany2022maniskill,
tao2024maniskill3}. Navigation requires locating indoor objects via
first-person discrete actions, challenging spatial memory. PrimitiveSkill
involves third-person 3D grounding, where the agent maps coordinate-based
reasoning (e.g., Panda arm pick-and-place) to physical interactions.

\textit{\textbf{Generative Reasoning:}} We evaluate open-ended creativity
via SVG Reconstruction \citep{rodriguez2025starvector}. The agent is tasked
with generating SVG code to replicate a target geometry within an
unbounded text-based action space. This environment serves as a stress test
for cross-modal consistency, requiring the alignment of abstract linguistic
commands with dense, pixel-level visual outcomes.

\begin{table}[H]
\centering
\caption{Action space definition for the Sokoban puzzle environment.}
\label{tab:sokoban_actions}
\begin{tabular}{ll}
\toprule
\textbf{Action} & \textbf{Operational Description} \\ \midrule
Up & Adjust the agent's spatial coordinates one cell upward within the grid. \\
Left & Translate the agent's position to the immediate left-adjacent cell. \\
Right & Shift the agent's location by one grid unit to the right. \\
Down & Relocate the agent to the cell directly below its current position. \\ \bottomrule
\end{tabular}
\end{table}

% --- Table 8: Sokoban Hyperparameters ---
\begin{table}[H]
\centering
\caption{Hyperparameter configurations and environmental constraints for Sokoban.}
\label{tab:sokoban_hyperparams}

\begin{tabularx}{\textwidth}{l c X} 
\toprule
\textbf{Parameter} & \textbf{Value} & \textbf{Description} \\ \midrule
dim\_room & (6, 6) & The spatial configuration of the navigation grid, defining the horizontal and vertical extent of the puzzle area. \\ \addlinespace
max\_steps & 100 & The absolute ceiling for sequential operations permitted within a single experimental episode. \\ \addlinespace
num\_boxes & 1 & The cumulative count of movable entities required to be successfully transitioned to designated target locations. \\ \addlinespace
min\_actions\_to\_succeed & 5 & The theoretical lower bound of atomic maneuvers necessary to achieve a successful task state from the initial configuration. \\ \addlinespace
max\_actions\_per\_step & 3 & The operational bandwidth or action capacity available to the agent during each discrete decision-making interval. \\ \addlinespace
max\_turns & 3 & The maximum temporal horizon, expressed in interactive turns, allotted for the agent to engage with the environment. \\ \bottomrule
\end{tabularx}
\end{table}

% --- Table 9: FrozenLake Action Space ---
\begin{table}[H]
\centering
\caption{Definition of the action space in FrozenLake.}
\label{tab:frozenlake_actions}
\begin{tabular}{ll}
\toprule
\textbf{Action} & \textbf{Description} \\ \midrule
Up & Shift the agent's position one cell northward. \\
Left & Displace the agent one cell to the left. \\
Right & Displace the agent one cell to the right. \\
Down & Shift the agent's position one cell southward. \\ \bottomrule
\end{tabular}
\end{table}

% --- Table 10: FrozenLake Hyperparameters ---
\begin{table}[H]
\centering
\caption{Environmental parameters for FrozenLake.}
\label{tab:frozenlake_hyperparams}
\begin{tabular}{lcl}
\toprule
\textbf{Parameter} & \textbf{Value} & \textbf{Description} \\ \midrule
desc & None & Map topology (randomly generated if unspecified). \\
is\_slippery & False & Boolean flag for stochastic ice surface (slippery) conditions. \\
size & 4 & Edge length of the square grid world. \\
max\_actions\_per\_step & 3 & Turn-level budget for agent action execution. \\
min\_actions\_to\_succeed & 5 & Minimal step count theoretically needed to reach the goal. \\
max\_turns & 3 & Maximum permitted sequence of interactive turns. \\ \bottomrule
\end{tabular}
\end{table}

% --- Table 11: Navigation Action Space ---
\begin{table}[H]
\centering
\caption{Interactive action set for the Navigation environment.}
\label{tab:nav_actions}
\begin{tabular}{ll}
\toprule
\textbf{Action} & \textbf{Description} \\ \midrule
MoveAhead / Back & Translational movement along the agent's longitudinal axis. \\
MoveRight / Left & Lateral displacement within the environment. \\
RotateRight / Left & Yaw adjustment in increments of 90 degrees. \\
LookUp / Down & Pitch adjustment of the camera view by 30-degree steps. \\ \bottomrule
\end{tabular}
\end{table}

% --- Table 12: Navigation Hyperparameters ---
\begin{table}[H]
\centering
\caption{System parameters for the Navigation benchmark.}
\label{tab:nav_hyperparams}
\begin{tabular}{lcl}
\toprule
\textbf{Parameter} & \textbf{Value} & \textbf{Description} \\ \midrule
resolution & 255 & Pixel density of the rendered visual input. \\
down\_sample\_ratio & 1.0 & Scaling coefficient for image pre-processing. \\
fov & 100 & Angular extent of the agent's observable visual field. \\
multiview & False & Toggle for concurrent multi-perspective camera streams. \\
max\_actions\_per\_step & 5 & Ceiling of actions per decision-making interval. \\
success\_threshold & 1.5 & Proximity criterion for defining goal achievement. \\
step\_length & 0.5 & Linear distance traversed in a single movement action. \\
max\_turns & 4 & Operational turn limit for environmental interaction. \\ \bottomrule
\end{tabular}
\end{table}

% --- Table 13: Action Space for PrimitiveSkill ---
\begin{table}[H]
\centering
\caption{Operational definitions of robotic primitives in the PrimitiveSkill environment.}
\label{tab:primitiveskill_actions}

\begin{tabularx}{\textwidth}{l X} 
\toprule
\textbf{Primitive Command} & \textbf{Robotic Implementation Logic} \\ \midrule
pick($x, y, z$) & Engage the robotic end-effector to capture the target entity at the specified Cartesian coordinates $(x, y, z)$ within the operational workspace. \\ \addlinespace
place($x, y, z$) & Disengage the gripper to deposit the currently manipulated object at the prescribed destination $(x, y, z)$. \\ \addlinespace
push($x_1, y_1, z_1, x_2, y_2, z_2$) & Apply a precise directional impulse to translate an object from its origin $(x_1, y_1, z_1)$ toward the target position $(x_2, y_2, z_2)$. \\ \bottomrule
\end{tabularx}
\end{table}

% --- Table 14: Hyperparameters for PrimitiveSkill ---

% \usepackage{booktabs}
% \usepackage{tabularx}

% --- Table 14: Hyperparameters for PrimitiveSkill ---
\begin{table}[H]
\centering
\caption{Operational constraints and resource allocations for the PrimitiveSkill benchmark.}
\label{tab:primitiveskill_hyperparams}
\begin{tabularx}{\textwidth}{l c X} 
\toprule
\textbf{Parameter} & \textbf{Value} & \textbf{Description} \\ \midrule
max\_actions\_per\_step & 2 & The maximum allowable count of basic manipulation primitives executable within a single interaction interval. \\ \addlinespace
max\_turns & 3 & The aggregate turn-level resource allocation designated for successfully fulfilling the complex manipulation objective. \\ \bottomrule
\end{tabularx}
\end{table}

% --- Table 15: Action Space for SVG Reconstruction ---
\begin{table}[H]
\centering
\caption{Generative action protocols and syntax definitions for SVG Reconstruction.}
\label{tab:svg_actions}
\begin{tabularx}{\textwidth}{l X} 
\toprule
\textbf{Action Type} & \textbf{Technical Description} \\ \midrule
SVG Code & Autonomous production of structured XML-based vector commands that define spatial path coordinates and fundamental geometric entities. \\ \bottomrule
\end{tabularx}
\end{table}

% --- Table 16: Hyperparameters for SVG Reconstruction ---

\begin{table}[H]
\centering
\caption{Dataset configurations and operational limits for SVG generation.}
\label{tab:svg_hyperparams}

\begin{tabularx}{\textwidth}{l l X} 
\toprule
\textbf{Parameter} & \textbf{Value} & \textbf{Description} \\ \midrule
dataset\_name & starvector/svg-icons-simple & The specific collection of vector icons utilized as the gold-standard reference for the reconstruction task. \\ \addlinespace
max\_turns & 2 & The maximum number of iterative cycles permitted for the progressive optimization of the generated SVG markup. \\ \bottomrule
\end{tabularx}
\end{table}

\end{document}